\documentclass[letterpaper]{article} % DO NOT CHANGE THIS
\usepackage{aaai2027}  % DO NOT CHANGE THIS
\usepackage[hyphens]{url}  % DO NOT CHANGE THIS
\usepackage{graphicx} % DO NOT CHANGE THIS
\usepackage{natbib}  % DO NOT CHANGE THIS AND DO NOT ADD ANY OPTIONS TO IT
\usepackage{caption} % DO NOT CHANGE THIS AND DO NOT ADD ANY OPTIONS TO IT
\usepackage{algorithm}
\usepackage{algorithmic}
\usepackage{amsmath}
\usepackage{amssymb}
\usepackage{array}
\usepackage{booktabs}
\usepackage{multirow}
\usepackage{tabularx}
\usepackage{arydshln}
\expandafter\let\csname endtabular*\endcsname\endtabular

\newcommand{\cmark}{\ensuremath{\checkmark}}
\newcommand{\xmark}{\ensuremath{\times}}

\usepackage{newfloat}
\usepackage{listings}
\DeclareCaptionStyle{ruled}{labelfont=normalfont,labelsep=colon,strut=off} % DO NOT CHANGE THIS
\floatstyle{ruled}
\newfloat{listing}{tb}{lst}{}
\floatname{listing}{Listing}

\usepackage{booktabs}

\title{VCEBench: A Large-Scale Video-Centric Benchmark for Video Capsule Endoscopy Analysis}
\author{
    {Shiyi Luo}\textsuperscript{\rm 1},
    {Mingshuo Liu}\textsuperscript{\rm 1},
    {Weining Shen}\textsuperscript{\rm 2},
    {Yifeng Yu}\textsuperscript{\rm 2},
    {Shangping Ren}\textsuperscript{\rm 3},
    {Yan S Zhao}\textsuperscript{\rm 4},
    {Yu Bai}\textsuperscript{\rm 5}\corresponding
}
\affiliations{
    \textsuperscript{\rm 1}{Computational Science Research Center, San Diego State University and University of California, Irvine, USA}\\
    \textsuperscript{\rm 2}{University of California, Irvine, USA}\\
    \textsuperscript{\rm 3}{San Diego State University, USA}\\
    \textsuperscript{\rm 4}{Drive Medical Inc, USA}\\
    \textsuperscript{\rm 5}{California State University, Fullerton, USA}\\
    {
\{luos24, mingshl5, weinings, yifengy\}@uci.edu, sren@sdsu.edu, yzhao@drivemedinc.com, ybai@fullerton.edu}
}

\begin{document}

\maketitle

\begin{abstract}
As the least invasive modality for visualizing the gastrointestinal tract, video capsule endoscopy (VCE) presents a distinctive long-video analysis problem. In VCE examinations, clinically relevant findings are sparse and embedded within tens of thousands of frames. The scale of these examinations has kept much of VCE artificial intelligence focused on isolated-frame classification, leaving a clinically important gap between recognizing selected images and locating abnormalities throughout a complete examination. Progress is further hindered by the lack of standardized benchmarks. Existing studies often use inconsistent data partitioning, task definitions, and evaluation protocols, which limit reproducibility and meaningful comparison across methods. To address these challenges, we introduce \textbf{VCEBench}, a large-scale video-centric benchmark for video capsule endoscopy analysis. VCEBench standardizes two VCE tasks: anomaly recognition and anatomical section classification. We instantiate VCEBench with \textbf{18} representative visual models spanning spatial, hybrid temporal, and spatiotemporal model families. To support this benchmark, VCEBench builds on Galar, released in 2025 and, to our knowledge, the only public full-examination VCE dataset with dense pathological annotations. However, its $\sim$580-GB footprint and frame-based structure impose substantial storage and I/O costs, limiting its broader adoption. We therefore develop \textit{GalarPack}, an efficient storage format that reduces Galar's storage footprint to 91.13 GB and accelerates data access by 1.83--3.26$\times$. We further introduce an \textit{anomaly-distribution-aware development split} and a \textit{multi-level evaluation protocol} to support standardized model comparisons and clinically relevant analyses. Comprehensive experiments provide reference baselines, highlight the task-dependent effects of temporal modeling in VCE, and position VCEBench as a bridge from image-level classification to full-examination video analysis.
\end{abstract}

\begin{links}
    \link{Code}{https://github.com/Lottie-641/VCEBench}

\end{links}

\section{Introduction}
\label{sec:intro}
Video capsule endoscopy (VCE) has become a key modality for gastrointestinal
(GI) examination, particularly for the small bowel, where it provides minimally invasive access to mucosal regions that remain difficult to inspect with
conventional endoscopy. By avoiding tube intubation, air insufflation, and
routine sedation, VCE is well suited to outpatient screening and long-segment mucosal assessment~\cite{melson2021video}. 
However, this patient-facing simplicity comes at a substantial interpretive burden: each VCE examination may generate 8--12 hours of recordings and typically 50,000--60,000 images, demanding 30--90 minutes of clinician review \cite{akpunonu2022capsule}. Thus, VCE is both a clinically valuable diagnostic modality and a challenging long-video understanding task.

\begin{figure*}[t]
\centering
\includegraphics[width=\textwidth]{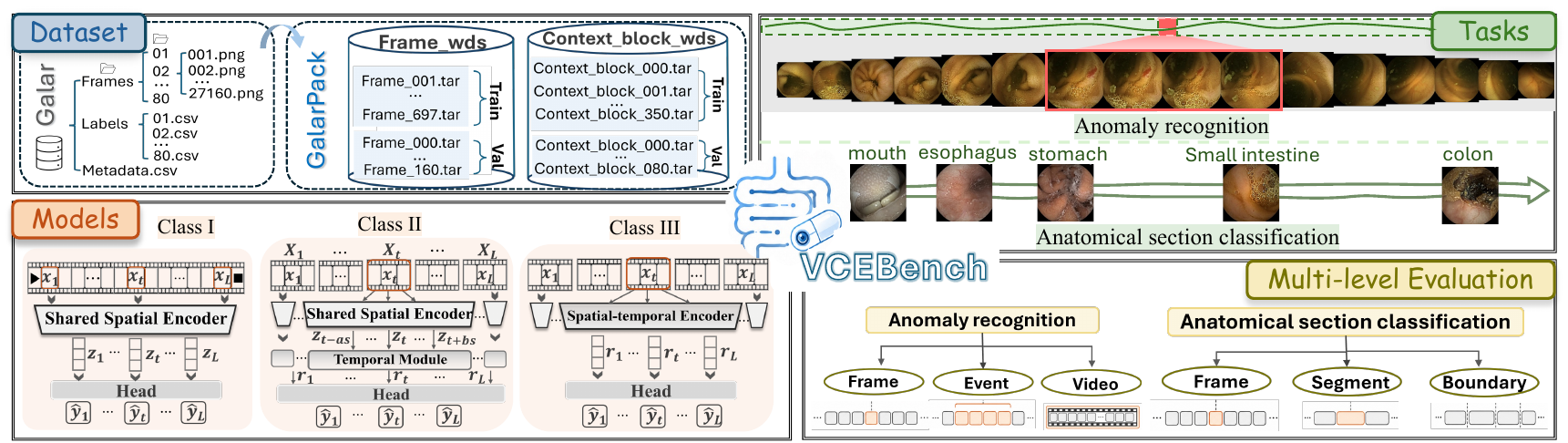}
\caption{
VCEBench overview. 
}
\label{fig:overview}
\end{figure*}
Artificial intelligence has emerged as a practical response to the
interpretive burden of VCE. Deep learning systems now detect and classify a
broad range of capsule-endoscopy findings
\cite{aoki2019automatic}, while capsule-specific datasets have facilitated model development~\cite{leenhardt2020cad,smedsrud2021kvasir}. 
Capsule Vision 2024 further introduced a challenge on ten-class abnormality classification using curated VCE frames
\cite{handa2024capsule}. 
The clinical potential is substantial: in a multicenter validation of 2,898 small-bowel capsule endoscopy examinations,
SmartScan-assisted reading reduced the mean number of images requiring review
from 27,910.8 to 779.2 per video and shortened mean reading time from 51.4 to
5.4 minutes \cite{xie2022development}.

However, current VCE AI remains limited by three closely related challenges.
\textit{First,} clinically relevant findings are sparse within full examinations. Debris, bubbles, poor illumination, and rapid viewpoint changes further complicate reliable anomaly recognition.
\textit{Second,} model development remains predominantly frame-centric, mainly because dense frame-by-frame annotation of 8--12-hour examinations is prohibitively labor-intensive. Many datasets therefore rely on curated frames. Although useful for learning spatial cues, this paradigm does not establish whether a model can analyze a complete examination end to end.
\textit{Finally,} inconsistent data splits and nonuniform evaluation protocols hinder systematic model development in VCE. By contrast, natural video understanding has benefited from established benchmarks and rapid advances in temporal modeling, masked pretraining, and video-language modeling~\cite{tong2022videomae, lin2024video}. However, the value of these advances for VCE remains unclear, making a standardized video-centric benchmark urgently needed. 

The 2025 release of Galar~\cite{lefloch2025galar} provides a timely opportunity to establish such a benchmark. To the best of our knowledge, Galar is the only public full-examination VCE dataset with dense frame-level pathological annotations. It comprises 80 videos, 3,513,539 annotated frames, and 29 functional, anatomical, and pathological labels.
Building on Galar, we introduce \textbf{VCEBench}, a large-scale, video-centric benchmark that connects efficient storage, video-level partitioning, model development, and multi-level evaluation. We instantiate VCEBench with \textbf{18} representative visual models on two clinically important tasks. Beyond providing reproducible reference baselines, VCEBench seeks to lower the barrier to video-centric research and draw broader attention to the unresolved challenges of VCE. Our contributions are threefold:

\begin{itemize}

    \item VCEBench provides standardized training and task-aware multi-level evaluation protocols for anomaly recognition and anatomical section classification across frame-wise spatial, hybrid temporal, and integrated spatiotemporal model families.

    \item We introduce \textit{GalarPack}, a compact and efficient data format for Galar that reduces storage from \(\sim\)580 GB to 91.13 GB across two complementary data views and accelerates data access by 1.83--3.26$\times$. We further develop an anomaly-distribution-aware development split that preserves broad abnormal-finding coverage under strict video-level separation.

    \item We evaluate \textbf{18} representative models under this framework and use the resulting reference baselines to examine whether temporal context contributes beyond isolated-frame recognition, how temporal models compare with strong spatial models, and at which evaluation levels temporal effects are most evident.

\end{itemize}

\section{Related Work}
\label{sec:Related Work}
\subsection{VCE AI in the Era of Modern Visual Modeling}

Artificial intelligence for VCE has advanced rapidly, but frame-level
recognition remains the dominant unit of learning and evaluation. Convolutional
models have achieved strong recognition of erosions, ulcers, and angiectasias
\cite{aoki2019automatic,leenhardt2019neural}, while clinically oriented
systems have shown that automated frame triage can substantially reduce reading
workload \cite{xie2022development}. Temporal modeling has been explored through recurrent context for anomaly classification \cite{mohammed2020ps}. Anatomical
localization also has been improved through temporal filtering
\cite{son2022small}
and hidden Markov decoding
\cite{werner2023precise}. 
However, these
approaches relied on different data sources and splits.
The absence of a unified evaluation standard has limited systematic model
development and slowed progress relative to mature video fields.

This modeling gap becomes especially apparent when VCE is viewed alongside white-light
colonoscopy, a closely related endoscopic field. Colonoscopy offers a more favorable setting for video-centric research, with more stable imaging and larger
collections of continuous clinical video. Additionally, REAL-Colon provides full clinical recordings for model development \cite{biffi2024real}. This foundation has
also enabled domain-specific representation learning, such as Endo-FM~\cite{wang2023foundation} and EndoMamba \cite{tian2025endomamba}. In parallel,
modern visual modeling has progressed from image foundation models such as DINOv3~\cite{simeoni2025dinov3} and vision-language models such as BiomedCLIP~\cite{zhang2023biomedclip} toward
large-scale video foundation models such as VideoMAE V2
\cite{wang2023videomae}, as well
as multimodal video-language models such as Video-LLaVA
\cite{lin2024video}. Although VCE offers a patient-friendly window into the GI tract, its promise remains only partially realized in video-centric AI. The path toward reliable full-examination understanding is both clinically compelling and technically demanding. 
VCEBench addresses this gap by connecting data organization, video-level partitioning, model development, and task-aware multi-level evaluation in a unified, reproducible benchmark framework.

\section{VCEBench: Benchmark Design}
\label{sec:VCEBench}
\subsubsection{\textbf{GalarPack}: Compact Storage and Efficient Data Access}

Our benchmark builds on Galar, which includes 22 Olympus Endocapsule 10 videos at $336\times336$ resolution and 58 PillCam SB2/SB3/Colon2 videos at $576\times576$, totaling 3,513,539 frames~\cite{lefloch2025galar}. Despite its value, Galar presents two practical barriers to broad adoption. First, its $\sim$580-GB footprint increases local storage and deployment costs. Second, its frame-per-file structure requires millions of small-file reads and repeated decoding, resizing, and annotation lookup, limiting input throughput. This overhead is amplified for temporal models, as overlapping clips repeatedly access the same frames~\cite{zhao2023training}.

Inspired by ~\cite{aizman2019high}, we therefore construct \emph{GalarPack} with two independently deployable, WebDataset-style views. The \texttt{frame\_wds} view is designed for frame-wise spatial models, whereas \texttt{context\_block\_wds} provides reusable temporal context for hybrid and integrated spatiotemporal models. During packaging, each source frame is decoded once, resized to \(224\times224\), and re-encoded as JPEG at quality \(q=90\).

\textbf{Frame-wise view.}
The \texttt{frame\_wds} view stores each preprocessed frame once as a JPEG file in WebDataset-style POSIX tar shards. This organization consolidates the original small-file collection into sequentially readable shards while preserving frame-level sample identity. With up to \(4096\) samples per shard, \texttt{frame\_wds} contains 698 training shards and 161 validation shards, occupying 46.39~GB.

\textbf{Temporal context view.}
For each target frame, the \texttt{context\_block\_wds} view constructs a target-anchored temporal clip within the same video. Clips from nearby targets are grouped into blocks, where overlapping frames are stored only once. The temporal offsets are recorded in the metadata, allowing the view to be regenerated with different context definitions. This view comprises 351 training shards and 81 validation shards, occupying 44.74~GB.

As a result, the complete GalarPack delivery occupies 91.13 GB. Detailed serialized examples of both \texttt{frame\_wds} and \texttt{context\_block\_wds}, together with their data-access cost analysis, are provided in Appendix~\ref{app:galarpack_structure}.
% ----------------------------------------------------------------------------------------------------------------
\begin{figure}[t]
\centering
\includegraphics[width=\columnwidth]
{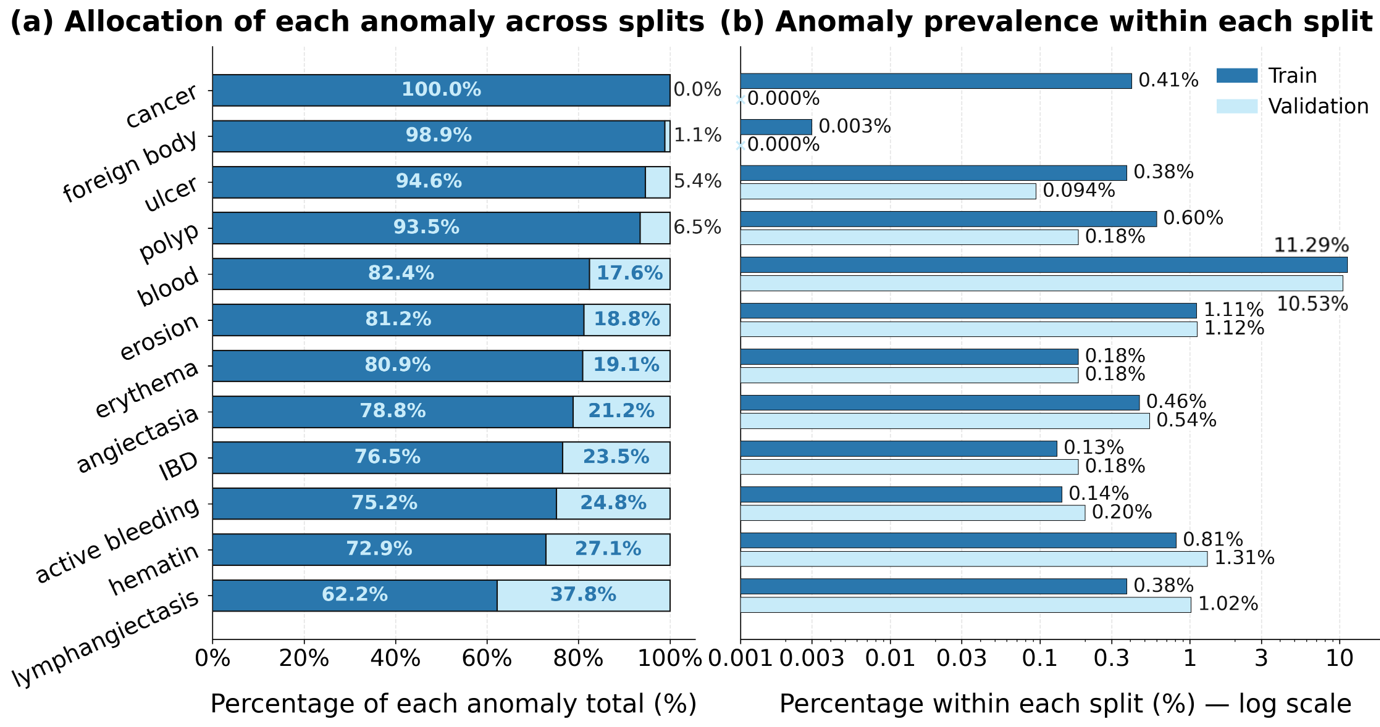}
\caption{
Abnormal-finding allocation and prevalence in the VCEBench development split.
}
\label{fig:anomaly_split_distribution}
\end{figure}
% ----------------------------------------------------------------------------------------------------------------
\subsubsection{Anomaly-Distribution-Aware Development Split}

Although Galar contains over three million annotated frames, only \(13.7\%\) are abnormal, with substantial imbalance across finding categories. The label distribution is reported in Appendix~\ref{app:related_work}. For anomaly recognition, the original Galar protocol uses a
\(3{:}3{:}2\) train--val--test split. Under this split, some rare findings have few positive examples for training. To establish a reproducible development protocol with broader abnormal-finding coverage, we therefore define an \(8{:}2\) video-level train--validation split. The resulting training set contains 2,857,781 frames from 64 videos (\(81.34\%\)), while the validation set contains 655,758 frames from 16 videos (\(18.66\%\)). Videos remain disjoint across subsets to prevent data leakage.

The proposed anomaly-distribution-aware split comprises two stages. \textit{Anomaly-aware allocation} defines the feasible search space by enforcing three requirements: (i) a fixed allocation of 64 training and 16 validation videos, (ii) the presence of every abnormal-finding category in the training set, and (iii) the presence of at least \(80\%\) of the abnormal-finding categories in the validation set. \textit{Distribution-aware refinement} then ranks the feasible video-level train--validation partitions according to both anomaly prevalence and the overall frame-level allocation. Specifically, each feasible partition is evaluated using
\(
J=\Phi_d+\Phi_f,
\)
where \(\Phi_d\) measures the frequency-weighted sum of absolute differences in anomaly prevalence between the training and validation sets across all abnormal-finding categories, and \(\Phi_f\) measures the deviation of the validation frame proportion from the target \(20\%\). The complete mathematical formulation and splitting algorithm are provided in Appendix~\ref{app:anomaly_distribution_split}. We approximate this constrained optimization through stochastic search over candidate video-level partitions. The selected partition is fixed across all VCEBench experiments and serves as the benchmark development split. The proposed splitting procedure can also be reused to construct coverage-aware partitions for future VCE datasets. As shown in Figure~\ref{fig:anomaly_split_distribution}, the selected split provides broad abnormal-finding coverage and generally similar anomaly rates between the training and validation sets while maintaining strict video-level separation.

\subsubsection{Cross-Dataset Evaluation on Kvasir-Capsule}

To assess generalization beyond the development split, we evaluated all Galar-trained models on Kvasir-Capsule~\cite{smedsrud2021kvasir} without target-domain fine-tuning. Kvasir-Capsule was acquired using the Olympus Endocapsule 10 system at \(336\times336\) resolution and provides only sparsely annotated frames. We therefore densely annotated ten complete examinations that together cover all nine of its abnormal-finding categories. Frame-level binary anomaly labels were created in Label Studio~\cite{labelstudio} by trained annotators and verified by a gastroenterologist with 30 years of experience. The resulting held-out test set comprises 411,600 frames from eight abnormal and two normal examinations (19,237--87,357 frames each). Abnormal frames account for \(5.07\%\) of the set and \(0.27\)--\(10.26\%\) of each abnormal examination, forming 79 abnormal episodes with a median length of 81 frames. Foreign bodies, which are nearly absent from Galar, were not labeled as anomalies. Results on the original sparse annotations are provided in Appendix~\ref{app:kvasir_results}.

\subsection{Task Definition}
VCEBench defines two clinically important tasks: \textit{anomaly recognition} and \textit{anatomical section classification}.
We derive the anomaly labels from the pathological annotations in Galar. The clinically abnormal finding set \(\mathcal{L}_{\mathrm{abn}}\) includes \textit{blood}, \textit{erosion}, \textit{hematin}, \textit{polyp}, \textit{angiectasia}, \textit{lymphangioectasis}, \textit{cancer}, \textit{erythema}, \textit{ulcer}, \textit{active bleeding}, \textit{IBD}, and \textit{foreign body}. A frame is considered anomalous if it contains at least one finding in \(\mathcal{L}_{\mathrm{abn}}\). We adopt the corrected anomaly annotations released by~\cite{Werner2026Mislabel}, who corrected 31,650 samples (0.9\%) using a mislabel detection pipeline. 
For anatomical section classification, we retain the original Galar annotations. The anatomical section set \(\mathcal{L}_{\mathrm{sec}}\) includes \textit{mouth}, \textit{esophagus}, \textit{stomach}, \textit{small intestine}, and \textit{colon}. Let \(V=(x_1,\ldots,x_t,\ldots,x_L)\) denote a VCE video containing \(L\) annotated frames, where \(x_t\in\mathbb{R}^{H\times W\times C}\) is the \(t\)-th frame.

\textbf{Task I: Anomaly Recognition.} For each frame, the abnormal finding annotation is represented by
\(
a_{t,\ell}\in\{0,1\}, \ \ell\in\mathcal{L}_{\mathrm{abn}}.
\)
For each frame \(x_{t}\), the binary anomaly target is defined as
\(
y_t^{a}
=
\mathbf{1}\!\left[
\sum_{\ell\in\mathcal{L}_{\mathrm{abn}}}
a_{t,\ell}>0
\right],
\) where \(\mathbf{1}[\cdot]\) denotes the indicator function. This task evaluates a model's ability to identify potentially abnormal frames for physician review.

\textbf{Task II: Anatomical Section Classification.}
Each frame \(x_{t}\) is assigned a multiclass anatomical section label
\(
y_{t}^{s}\in\{0,\ldots,K_{\mathrm{sec}}-1\},
\) where \( K_{\mathrm{sec}}=5,
\)
corresponding to the five regions in \(\mathcal{L}_{\mathrm{sec}}\). This task evaluates anatomical context recognition and localization along the gastrointestinal tract.

\begin{table*}[t]
\centering

{%
\small
\setlength{\tabcolsep}{1mm}

\begin{tabular}{@{}clcccccccccc@{}}
\toprule
&\multirow{2}{*}{\textbf{Model}}\ \ \ \ \ \ \ \ \ \ \ \ \ \ \ \ \ \ \ \ \ \  \ \ \
&\multirow{2}{*}{\textbf{Pretrain}} \ \ \ \ \ \ \ \ 
& \multicolumn{4}{c}{\textbf{Frame-Level}}
& \multicolumn{2}{c}{\textbf{Event-Level}}
& \multicolumn{2}{c}{\textbf{Model Complexity}} \\
\cmidrule(lr){4-7}
\cmidrule(lr){8-9}
\cmidrule(lr){10-11}
&
&
& AUPRC$\ \uparrow$
& F1$\ \uparrow$\ \ 
& Sens.$\ \uparrow$\ \ 
& Spec.$\ \uparrow$
& ER@3FPV$\ \uparrow$
& Recall$\ \uparrow$
& \# of Params
& GFLOPs \\
\midrule

\multirow{8}{*}{%
  \rotatebox[origin=c]{90}{\textbf{Class I}}}
& MobileNetV4-Small &ImageNet-1K
& 0.8142 & 0.7343 & 0.6057 & \underline{0.9932}
& 0.3433 & 0.4378
 & 2.494M & 0.189G \\

& RepViT-M1 &ImageNet-1K
& 0.8659 & 0.7907 & 0.7112 & 0.9864
& 0.3176 & 0.4807
 & 4.716M & 0.831G \\

\cdashline{2-12}
\noalign{\vskip 0.4ex}

& VisionMamba-Tiny &ImageNet-1K
& 0.8803 & 0.7873 & 0.7135 & 0.9846
& 0.2704 & 0.3734
 & 7.06M & 6.75G\\

& ResNet50 &ImageNet-1K
& 0.8752 & 0.7925 & 0.7185 & 0.9853
& \textbf{0.3734} & 0.4979
 & 23.51M & 4.109G \\

& Swin-Tiny &ImageNet-1K
& 0.8743 & 0.7740 & 0.6912 & 0.9853
& \underline{0.3605} & 0.4764
 & 27.52M & 4.508G \\

& ConvNeXt V2-Tiny &ImageNet-1K
& 0.8764 & 0.7842 & 0.7072 & 0.9850
& 0.2661 & 0.3519
 & 27.87M & 4.47G \\

& DINOv2-Base &LVD-142M
& \textbf{0.8976} & 0.8123 & \underline{0.7669} & 0.9811
& 0.2790 & 0.4163 
 & 85.73M & 21.97G \\

& DINOv3-Base &LVD-1689M
& \underline{0.8928} & \textbf{0.8172} & 0.7407 & 0.9888
& 0.3476 & 0.4292
 & 85.64M & 17.21G \\

\midrule

\multirow{3}{*}{%
  \rotatebox[origin=c]{90}{\textbf{Class II}}}
& TSM ResNet50 &ImageNet-1K
& 0.8690 & 0.7834 & 0.7455 & 0.9755
& 0.3262 & 0.4549
 & 23.51M & 32.88G \\

& TDN ResNet50 &ImageNet-1K
& 0.8713 & 0.8018 & 0.7371 & 0.9842
& 0.3047 & 0.3906
 & 25.36M & 32.88G \\

& Swin-Tiny TCN &ImageNet-1K
& 0.8884 & 0.8053 & 0.7576 & 0.9807
& 0.3262 & 0.4678
 & 29.49M & 36.08G \\

\midrule

\multirow{7}{*}{%
  \rotatebox[origin=c]{90}{\textbf{Class III}}}

& X3D-S &Kinetics-400
& 0.8838 & 0.7973 & 0.7577 & 0.9778
& 0.3004 & \textbf{0.5365}
 & 2.977M & 2.449G \\

& MoViNet-A0 &Kinetics-600
& 0.8703 & 0.7807 & 0.7354 & 0.9769
& 0.2833 & \underline{0.5064}
 & 0.898M & 0.694G \\

\cdashline{2-12}
\noalign{\vskip 0.4ex}

& VideoMamba-Tiny &Kinetics-400
& 0.8830 & 0.8067 & 0.7606 & 0.9805
& 0.2532 & 0.4764
 & 6.96M & 14.52G \\

& SlowFast R50 &Kinetics-400
& 0.7956 & 0.7283 & 0.5889 & \textbf{0.9956}
& 0.2876 & 0.4034
 & 33.56M & 6.954G \\

& Video Swin-Tiny &Kinetics-400
& 0.8826 & \underline{0.8149} & \textbf{0.7682} & 0.9818
& 0.2747 & 0.4635
 & 27.85M & 19.77G \\

& UniFormerV2-B &WIT-400M
& 0.8397 & 0.7475 & 0.6950 & 0.9744
& 0.2575 & 0.3219
 & 116.6M & 135.2G \\

& VideoMAE V2-B &Kinetics-710
& 0.8638 & 0.7935 & 0.7419 & 0.9801
& 0.2918 & 0.4335
 & 86.84M & 67.59G \\

\bottomrule
\end{tabular}
}

\caption{Development baselines for anomaly recognition. Bold: best; underlined: second best.}
\label{tab:anomaly-classification}
\vspace{-4mm}
\end{table*}

\begin{table*}[t]
\centering

{%
\small
\setlength{\tabcolsep}{1mm}

\begin{tabular}{@{}clcccccccccc@{}}
\toprule
&
\multirow{2}{*}{\textbf{Model}}
& \multicolumn{4}{c}{\textbf{Frame-Level}$\uparrow$}
& \multicolumn{2}{c}{\textbf{Segment-Level}$\uparrow$}
& \multicolumn{2}{c}{\textbf{Boundary-Level}}
& \multicolumn{2}{c}{\textbf{Model Complexity}} \\
\cmidrule(lr){3-6}
\cmidrule(lr){7-8}
\cmidrule(lr){9-10}
\cmidrule(lr){11-12}
&
& Macro-F1
& Recall
& AUROC
& MCC
& mAP@0.5
& mAP@0.75
& B-Acc@100$\uparrow$
& NSLE$\downarrow$
& \# of Params
& GFLOPs \\
\midrule

\multirow{8}{*}{%
  \rotatebox[origin=c]{90}{\textbf{Class I}}}
& MobileNetV4-Small
& 0.6735 & 0.7281 & 0.9013 & 0.7302
& 0.2251 & 0.1461 & 0.6707 & 0.1653
& 2.499M & 0.189G \\

& RepViT-M1
& 0.7100 & 0.7272 & 0.8550 & 0.7652
& 0.2822 & 0.1668 & 0.7024 & 0.1816
& 4.719M & 0.831G \\

\cdashline{2-12}
\noalign{\vskip 0.4ex}

& VisionMamba-Tiny
& 0.7127 & 0.7015 & 0.9415 & 0.7624
& 0.2564 & 0.1878 & 0.6860 & 0.1705
&7.06M & 6.75G \\

& ResNet50
& 0.6938 & 0.7352 & 0.9171 & 0.7452
& 0.2875 & 0.1840 & 0.7195 & 0.1607
& 23.52M & 4.109G \\

& Swin-Tiny
& 0.7279 & 0.7405 & 0.9468 & 0.7536
& 0.2644 & 0.2006 & 0.7237 & 0.1531
& 27.52M & 4.508G \\

& ConvNeXt V2-Tiny
& 0.7460 & 0.7494 & 0.9599 & 0.7810
& 0.2752 & 0.2185 & 0.6829 & 0.1514
& 27.87M & 4.47G \\

& DINOv2-Base
& \underline{0.7632} & 0.7485 & \underline{0.9667} & \textbf{0.8446}
& 0.2418 & 0.1858 & 0.6667 & \underline{0.1213}
& 85.73M & 21.97G \\

& DINOv3-Base
& \textbf{0.7770} & \textbf{0.7646} & 0.9555 & \underline{0.8244}
& 0.3353 & 0.2438 & 0.7674 & 0.1372
& 85.65M & 17.21G \\

\midrule

\multirow{3}{*}{%
  \rotatebox[origin=c]{90}{\textbf{Class II}}}
& TSM ResNet50
& 0.7076 & 0.7412 & 0.9382 & 0.7819
& \textbf{0.4466} & \textbf{0.3220} & 0.7111 & 0.1710
& 23.52M & 32.88G \\

& TDN ResNet50
& 0.6891 & 0.7405 & 0.9466 & 0.7603
& 0.4085 & 0.2768 & \underline{0.7791} & 0.1293
& 25.37M & 32.88G \\

& Swin-Tiny TCN
& 0.7273 & 0.7488 & 0.8818 & 0.7372
& \underline{0.4405} & \underline{0.3097} & \textbf{0.7841} & 0.1462
& 29.49M & 36.08G \\

\midrule

\multirow{7}{*}{%
  \rotatebox[origin=c]{90}{\textbf{Class III}}}

& X3D-S
& 0.7343 & \underline{0.7567} & 0.9321 & 0.7630
& 0.4221 & 0.2863 & 0.7326 & 0.1565
& 2.985M & 2.449G \\

& MoViNet-A0
& 0.6452 & 0.6777 & 0.8407 & 0.7687
& 0.2897 & 0.1929 & 0.6892 & 0.1468
& 0.9M & 0.694G \\

\cdashline{2-12}
\noalign{\vskip 0.4ex}

& VideoMamba-Tiny
& 0.7253 & 0.7401 & 0.9477 & 0.7226
& 0.3204 & 0.2418 & 0.7375 & \textbf{0.1154}
& 6.96M & 14.52G \\

& SlowFast R50
& 0.6261 & 0.6943 & 0.9455 & 0.6659
& 0.2186 & 0.1054 & 0.5263 & 0.2735
& 33.57M & 6.95G \\

& Video Swin-Tiny
& 0.7244 & 0.7264 & \textbf{0.9711} & 0.7352
& 0.3925 & 0.3036 & 0.7381 & 0.1284
& 27.85M & 19.77G \\

& UniFormerV2-B
& 0.7142 & 0.7138 & 0.9546 & 0.7169
& 0.2593 & 0.1563 & 0.6341 & 0.1857
& 116.6M & 135.2G \\

& VideoMAE V2-B
& 0.7019 & 0.7169 & 0.9472 & 0.7120
& 0.2970 & 0.1733 & 0.6951 & 0.1584
& 86.84M & 67.59G \\

\bottomrule
\end{tabular}
}

\caption{Development baselines for anatomical section classification. Bold: best; underlined: second best.}
\label{tab:section-classification}
\end{table*}
\subsection{Representative Visual Model Families}

Before Galar's release in 2025, most public VCE datasets provided annotations only for sparsely sampled or curated frames. Consequently, prior studies largely treated frames independently, leaving full-video anomaly recognition underexplored despite the temporal continuity of clinical examinations. We therefore adopt a unified video-centric taxonomy to systematically investigate temporal modeling in VCE.
For each target frame \(x_t\), we construct a target-anchored clip
\(X_t=(\bar{x}_{t-as},\ldots,\bar{x}_{t-s},x_t,
\bar{x}_{t+s},\ldots,\bar{x}_{t+bs})\) of length \(L_c\) and temporal
sampling stride \(s\), where \(a=\lfloor L_c/2\rfloor\),
\(b=L_c-1-a\). Boundary clips are padded by repeating the first or last frame.
Following prior work~\cite{tran2015learning}, we group models into three classes based on whether and where temporal interaction is introduced: Class~I \textit{frame-wise spatial models}, Class~II \textit{hybrid temporal models}, and Class~III \textit{integrated spatiotemporal models}.

\textbf{Class I: Frame-wise spatial model.}
Each frame \(x_t\) is processed independently by a shared 2D spatial
encoder. Specifically, the model computes
\(z_t=f_{\theta}^{S}(x_t)\) and predicts
\(\hat{y}_t=h_{\phi}(z_t)\), where
\(f_{\theta}^{S}\) denotes the spatial encoder and \(h_{\phi}\) denotes the
classification head. Class~I models included in our benchmark are ResNet50~\cite{he2016deep}, Swin~\cite{liu2021swin}, 
ConvNeXt V2~\cite{woo2023convnext},
MobileNetV4~\cite{qin2024mobilenetv4},
RepViT~\cite{wang2024repvit}, VisionMamba~\cite{zhu2024vision},
DINOv2~\cite{oquab2024dinov2}, and
DINOv3~\cite{simeoni2025dinov3}.

\textbf{Class II: Hybrid temporal model.}
For each target frame \(x_t\), the target-anchored clip \(X_t\) is processed
frame-wise by a shared 2D spatial encoder, yielding
\(\mathbf{Z}_t=f_{\theta}^{S}(X_t)\), where \(f_{\theta}^{S}\) is applied
independently to each frame. The feature sequence is then temporally
contextualized as \(\mathbf{R}_t=A_{\omega}(\mathbf{Z}_t)\), and the
target-aligned feature \(r_t\in\mathbf{R}_t\) produces the prediction
\(\hat{y}_t=h_{\phi}(r_t)\). 
The temporal module \(A_{\omega}\) may use temporal convolution, feature shifting, or temporal difference modeling.
Class~II includes 
TCN~\cite{bai2018empirical}, TSM~\cite{lin2019tsm}, and
TDN~\cite{wang2021tdn}.

\textbf{Class III: Integrated spatiotemporal model.}
For each target frame \(x_t\), the clip \(X_t\) is jointly processed
by an integrated spatiotemporal backbone as
\(\mathbf{R}_t=f_{\theta}^{ST}(X_t)\). The target-aligned feature
\(r_t\in\mathbf{R}_t\) produces the prediction
\(\hat{y}_t=h_{\phi}(r_t)\). Cross-frame interaction is thus built
directly into the backbone through joint or factorized spatiotemporal convolution, attention, or state-space modeling. Class~III includes
SlowFast-R50~\cite{feichtenhofer2019slowfast},
X3D~\cite{feichtenhofer2020x3d},
MoViNet~\cite{kondratyuk2021movinets},
Video Swin~\cite{liu2022video},
UniFormerV2~\cite{li2022uniformerv2},
VideoMAE V2~\cite{wang2023videomae} and VideoMamba~\cite{li2024videomamba}. 

\subsection{Multi-Level Evaluation Protocol}
Frame-level metrics are standard for classification but do not fully capture the temporal and examination-level structure of VCE. Abnormal episodes may span many frames and vary in visibility because of capsule motion and viewpoint changes~\cite{adewole2021unsupervised,oh2023video}, motivating event-level evaluation. Likewise, anatomical section classification requires coherent gastrointestinal intervals and accurate transition localization beyond isolated frame labels~\cite{son2022small,nam2024realtime}. We therefore introduce task-specific multi-level protocols for standardized comparison and clinically motivated analysis. The metrics are summarized below, with detailed formulations in Appendix~\ref{app:multi_level_evaluation}.

\subsubsection{Anomaly recognition.}
Anomaly recognition is evaluated at the \textit{frame}, \textit{event}, and \textit{video} levels.

\textit{Frame-level} metrics characterize model discrimination under identical
annotations, including AUPRC, AUROC, F1 score, sensitivity, specificity, and
balanced accuracy.

\textit{Event-level} metrics evaluate recovery of abnormal episodes. EventRecall measures overall event recall, while EventRecall@\(\{1,3,5\}\)FP/video reports recall under fixed false-positive budgets. ReviewBurden@EventRecall\(\geq95\%\) measures the fraction of frames requiring review to retain at least \(95\%\) event recall.

\textit{Video-level} metrics assess examination-level discrimination and triage in datasets containing both normal and abnormal examinations. AUPRC and AUROC measure risk ranking, while Specificity@Sensitivity\(\geq95\%\) and VideoExclusionRate@Sensitivity\(\geq95\%\) quantify low-risk exclusion at high sensitivity.

\subsubsection{Anatomical section classification.}
This task is evaluated at the \textit{frame}, \textit{segment}, and
\textit{boundary levels}.

\textit{Frame-level} metrics, including Macro-F1, Macro-Recall, macro
one-vs-rest AUROC, and multiclass Matthews correlation coefficient (MCC),
measure recognition performance across imbalanced anatomical classes.

\textit{Segment-level} metrics assess whether frame predictions form correctly localized anatomical intervals, using mAP@0.5 and mAP@0.75.

\textit{Boundary-level} metrics assess anatomical transition localization and section-length consistency. Boundary frame error (BFE) and B-Acc@100 measure boundary accuracy, while normalized section-length error (NSLE) quantifies deviation from ground-truth section length.

\section{VCEBench Experiments and Analysis}
\label{sec:experiments}

\subsection{Experimental Setup}

All backbones were initialized from pretrained checkpoints and fine-tuned on the VCEBench training partition. Temporal models used \(L_c=8\)-frame clips sampled at stride \(s=4\), with offsets
\(\Delta=\{-16,\allowbreak -12,\allowbreak -8,\allowbreak -4,
\allowbreak 0,\allowbreak 4,\allowbreak 8,\allowbreak 12\}\).
Within each task, all models shared the same \(224\times224\) input resolution, batch size \(B=64\), and training budget of \(I=89{,}306\) iterations. The learning-rate schedule comprised \(I_w=4{,}465\) warmup iterations followed by cosine decay, with validation every 5,582 iterations. Optimizer settings were model-specific. Anomaly recognition used weighted binary cross-entropy and validation frame AUPRC for checkpoint selection; anatomical section classification used weighted cross-entropy and validation frame macro-F1. Galar results on the fixed validation partition serve as development-set reference baselines under the common VCEBench protocol. Experiments were conducted on four NVIDIA A100 GPUs.
\vspace{-3mm}
\subsection{Main Model-Family Comparison}

Tables~\ref{tab:anomaly-classification} and~\ref{tab:section-classification} report representative development-set reference baselines under the common VCEBench protocol. At the frame level, strong modern spatial encoders remain highly competitive across both tasks. DINOv2-Base achieves an anomaly frame AUPRC of \(0.8976\), while DINOv3-Base obtains an F1 score of \(0.8172\). This strength is particularly evident in anatomical section classification, where DINOv3-Base achieves the highest Macro-F1 of \(0.7770\), surpassing all Class~II and Class~III models. These results suggest that large-scale pretrained spatial representations effectively capture local appearance, texture, and morphological cues.

Hybrid temporal models show competitive performance across both tasks. For anomaly recognition, adding TCN to Swin-Tiny improves AUPRC, F1, and sensitivity by 1.41, 3.13, and 6.64 percentage points, respectively, approaching the strongest spatial models. For anatomical section classification, TSM ResNet50 and Swin-Tiny TCN improve mAP@0.5 and mAP@0.75 by 10.91--17.61 percentage points over their corresponding spatial backbones. Swin-Tiny TCN also achieves the highest B-Acc@100 of \(0.7841\), indicating more accurate localization of anatomical transitions.

Integrated spatiotemporal models show model-dependent performance. X3D-S and MoViNet-A0 achieve the highest anomaly event Recall values, at \(0.5365\) and \(0.5064\), respectively, while maintaining low model complexity. In contrast, larger models such as UniFormerV2-B and VideoMAE V2-B incur much higher computational costs without commensurate performance gains. The rarity and sparsity of abnormal findings may limit the extent to which larger models can realize their capacity in this setting.

At the video level, all Galar validation videos are positive, making binary ranking degenerate. Because all models yield a Video AUPRC of \(1.0\), this metric is omitted from Table~\ref{tab:anomaly-classification}.
Overall, in the current setting, strong spatial models remain competitive at the frame level, whereas temporal modeling shows its clearest benefits at the segment level, with model-dependent effects at the event and boundary levels. These patterns suggest that temporal context can consolidate fragmented predictions and improve anatomical transition localization beyond what frame-level metrics capture.

\begin{figure}[t]
\centering
\includegraphics[width=\columnwidth]{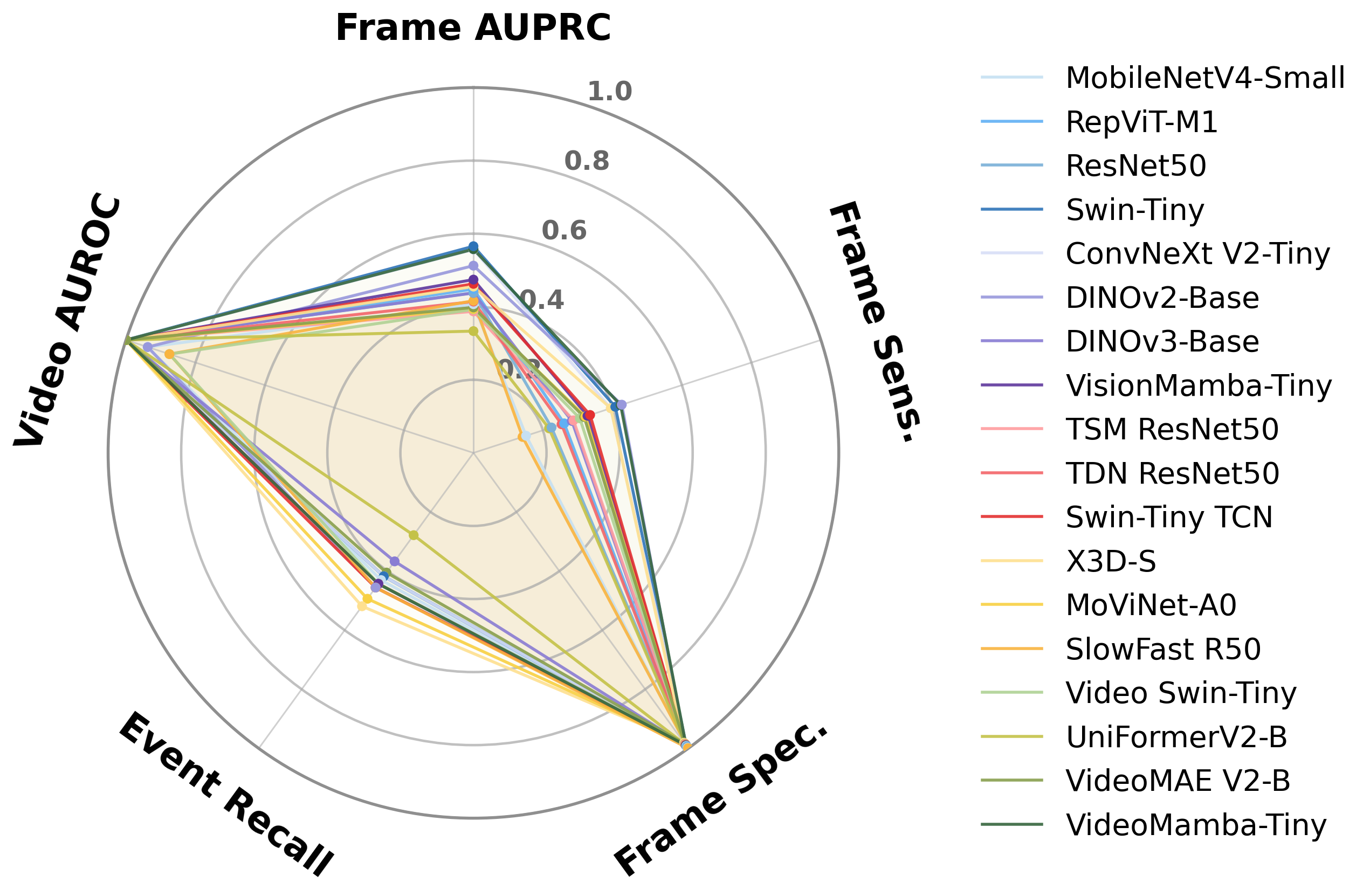}
\caption{
Held-out test performance on Kvasir-Capsule.}
\vspace{-3mm}
\label{fig:kvasir_dense_five_metric}
\end{figure}

\subsection{Cross-Dataset Evaluation on Kvasir-Capsule}
Figure~\ref{fig:kvasir_dense_five_metric} summarizes held-out test performance at decision thresholds fixed on the Galar validation set; detailed results with confidence intervals are provided in Appendix~\ref{app:kvasir_results}. Frame AUPRC is lower than on Galar under the lower anomaly prevalence and the cross-dataset shift. The transferred thresholds become conservative: specificity remains above \(0.98\), whereas sensitivity falls from \(0.59\)--\(0.77\) on Galar to \(0.14\)--\(0.43\), so the loss appears as missed abnormal frames rather than false alarms. Strong spatial models remain competitive, with Class~I models holding four of the five highest frame AUPRCs. X3D-S and MoViNet-A0 again achieve the highest event Recall, at \(0.5190\) and \(0.4937\), close to their Galar values of \(0.5365\) and \(0.5064\). At the video level, most models score every abnormal examination above both normal ones. Because the video-level score is the maximum frame-level score, a single confidently detected frame suffices for this separation, which makes flagging an abnormal examination much easier than recovering its episodes.

\subsection{Data Access Efficiency of GalarPack}
\label{sec:galarpack_efficiency}

We evaluated the data-access efficiency of GalarPack on the anomaly recognition task. For a dimension-matched comparison, we used the original Galar frames resized to \(224\times224\), matching the GalarPack inputs. We measured end-to-end input-pipeline time, including loading, decoding, batching, and temporal clip assembly; model inference and metric computation were excluded.
All runs were performed on an Intel Xeon Gold 6430--based server with 128 visible logical CPUs and 503.6 GiB RAM, using four PyTorch DataLoader workers under warm-cache conditions on SATA storage mounted with ext4. Each repeat consisted of 50 warm-up batches followed by 1,000 timed batches at a batch size of 64, totaling 64,000 target samples. Results are reported as mean \(\pm\) standard deviation over three repeats.
Table~\ref{tab:galarpack-efficiency} shows that GalarPack provides \(1.83\)--\(1.89\times\) input-pipeline speedups for frame-based spatial models and \(2.60\)--\(3.26\times\) speedups for clip-based temporal models, with AUPRC differences remaining within one percentage point across all models.

\begin{table}[t]
\centering
\small
\setlength{\tabcolsep}{2pt}
\renewcommand{\arraystretch}{1.05}

\begin{tabularx}{\columnwidth}{
@{}
>{\raggedright\arraybackslash}X
cccc
@{}
}
\toprule
\raisebox{0.6ex}{\textbf{Model}}
& \shortstack{\textbf{Galar}\\(min)}
& \shortstack{\textbf{GalarPack}\\(min)}
& \raisebox{0.6ex}{\textbf{Speedup}}
& \shortstack{\(\boldsymbol{\Delta}\)\textbf{AUPRC}\\(pp)} \\
\midrule

\multicolumn{5}{@{}l}{\textit{Frame-wise models}} \\

ResNet50
& \(0.92 \pm 0.00\)
& \(0.50 \pm 0.04\)
& \(1.83\times\)
& \(-0.90\) \\

Swin-Tiny
& \(0.92 \pm 0.00\)
& \(0.49 \pm 0.01\)
& \(\mathbf{1.89}\times\)
& \(0.00\) \\

\addlinespace[0.3ex]
\multicolumn{5}{@{}l}{\textit{Clip-based models}} \\

TSM ResNet50
& \(7.33 \pm 0.02\)
& \(2.82 \pm 0.04\)
& \(2.60\times\)
& \(-0.71\) \\

Swin-Tiny TCN
& \(7.33 \pm 0.03\)
& \(2.82 \pm 0.04\)
& \(2.60\times\)
& \(-0.96\) \\

SlowFast R50
& \(6.64 \pm 0.01\)
& \(2.04 \pm 0.02\)
& \(\mathbf{3.26\times}\)
& \(+0.99\) \\

Video Swin-Tiny
& \(6.67 \pm 0.01\)
& \(2.05 \pm 0.01\)
& \(3.25\times\)
& \(-0.64\) \\

\bottomrule
\end{tabularx}

\caption{Input-pipeline efficiency of GalarPack.}
\label{tab:galarpack-efficiency}
\vspace{-3mm}
\end{table}

\begin{figure*}[t]
\centering
\includegraphics[width=0.99\textwidth]
{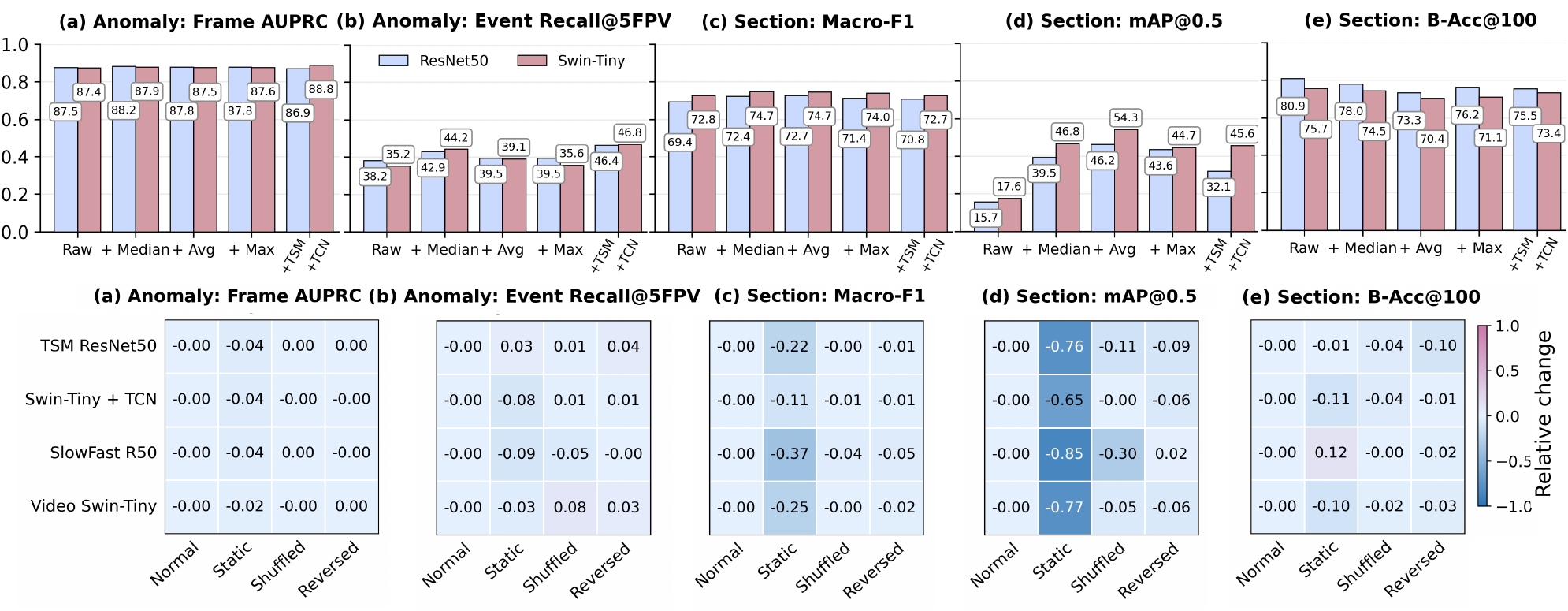}
\caption{
Temporal-model analysis. Top: raw spatial-model predictions, post-hoc smoothing, and learned temporal models. Bottom: clip-order ablation; cells report relative changes from normal inference under static, shuffled, and reversed clips.
}
\label{fig:temporal}
\end{figure*}

\section{Discussion}
\label{sec:discussion}

\subsection{Learned Temporal Modeling versus Post-Hoc Temporal Smoothing}
\label{sec:smoothing_vs_temporal}

A key question is whether temporal-model gains arise from learned cross-frame modeling or can be reproduced by post-hoc smoothing of single-frame predictions. We examined this in the ResNet50 and Swin-Tiny families by comparing raw spatial outputs, post-hoc smoothing using \textit{median filtering}, \textit{moving-average filtering}, and \textit{temporal max pooling}, and learned temporal models. To isolate these effects, the two additional evaluation-time post-processing windows for event-, segment-, and boundary-level metrics were set to 1.

% \begin{figure*}[t]
% \centering
% \includegraphics[width=0.99\textwidth]
% {Figures/discussion.pdf}
% \caption{
% Temporal-model analysis. Top: raw spatial-model predictions, post-hoc smoothing, and learned temporal models. Bottom: clip-order ablation; cells report relative changes from normal inference under static, shuffled, and reversed clips.
% }
% \label{fig:temporal}
% \end{figure*}

For anomaly recognition, the top row of Fig.~\ref{fig:temporal}(a)--(b) shows that post-hoc smoothing and learned temporal modeling provide no clear benefit in frame-level AUPRC. At the event level, however, learned temporal models yield the largest gains among the compared variants. Relative to the raw spatial backbones, TSM and TCN improve Event Recall@5FPV by \(8.2\) and \(11.6\) percentage points, respectively. These results suggest that learned temporal context can aggregate uncertain frame-level cues and improve event recovery.
For section classification, the top row of Fig.~\ref{fig:temporal}(c)--(e) shows that post-hoc filtering produces modest Macro-F1 gains but substantially improves segment localization. Relative to raw spatial predictions, smoothing and learned temporal modeling increase mAP@0.5 by \(16.4\)--\(36.7\) percentage points at a cost of \(1.2\)--\(7.6\) in B-Acc@100. This pattern is consistent with frame-to-frame prediction flickering, which both approaches suppress to produce more coherent anatomical intervals. Although smoothing achieves comparable mAP@0.5 overall, it may blur anatomical transitions.

\subsection{Temporal Context and Clip-Order Ablation}
\label{sec:clip_order_ablation}

To disentangle neighboring-context and temporal-order effects, we performed an inference-only clip-order ablation on four temporal models from the ResNet50 and Swin-Tiny families using four modes: \textit{normal} preserved the original order; \textit{static} repeated the target frame across the clip; \textit{shuffled} randomly permuted the neighboring frames; and \textit{reversed} inverted the clip order. The target frame remained centered in all conditions. Results are reported as relative changes from normal inference, with negative values indicating degradation.
As shown in the bottom panels of Fig.~\ref{fig:temporal}(a)--(b), all clip perturbations change anomaly performance by less than \(10\%\). The static mode causes a modest drop, whereas shuffling and reversal have little effect. In this setting, anomaly gains therefore appear to arise mainly from neighboring-frame context rather than exact chronological order. For anatomical section classification, Fig.~\ref{fig:temporal}(c)--(d) shows a stronger dependence on surrounding context. The static condition clearly degrades frame-level Macro-F1 and reduces segment-level mAP@0.5 by \(65\%\)--\(85\%\) relative to normal order. Shuffling and reversal have much smaller, model-dependent effects: Macro-F1 changes by at most \(5\%\) and mAP@0.5 by at most \(11\%\), except for SlowFast R50, whose mAP@0.5 drops by \(30\%\) under shuffling. These results suggest that section classification depends more on neighboring context than on exact temporal order.

Overall, these controlled comparisons suggest that temporal effects in VCE are task dependent. Anomaly recognition appears to benefit mainly from neighboring visual evidence, whereas anatomical section classification relies more strongly on structured temporal context. These findings motivate task-specific temporal designs that preserve brief anomaly cues while maintaining coherent anatomical intervals and boundaries.

\section{Conclusion}
\label{sec:conclusion}

We introduced \textbf{VCEBench}, a video-centric benchmark framework that connects \textit{GalarPack}, an anomaly-distribution-aware development split, common model-development procedures, and task-aware multi-level evaluation in a reproducible workflow. GalarPack reduces Galar's storage footprint from \(\sim\)580 GB to 91.13 GB and accelerates input pipelines by \(1.83\)--\(3.26\times\). We instantiate VCEBench with 18 representative spatial, hybrid temporal, and integrated spatiotemporal models on anomaly recognition and anatomical section classification, providing development-set reference baselines. We further provide dense frame-level anomaly labels for ten complete Kvasir-Capsule examinations, verified by a gastroenterologist with 30 years of experience, and evaluate all models on this held-out test set.

Across these baselines, strong spatial encoders remain competitive at the frame level, whereas temporal modeling shows its clearest effects at the segment level, with model-dependent effects at the event and boundary levels. Controlled analyses suggest that anomaly recognition benefits mainly from neighboring visual context, while anatomical section classification depends more strongly on structured temporal context. VCEBench thus provides reusable infrastructure for data preparation, partition construction, model development, and multi-level analysis of full-examination VCE. We encourage the development of larger, densely annotated full-examination VCE datasets building on this framework. Future work should also explore computationally efficient training strategies to address the exceptionally long visual sequences inherent in VCE, where a single examination typically comprises tens of thousands of frames.

\bibliography{aaai}

\appendix
\setcounter{secnumdepth}{2}
\section{Additional Related Work}
\label{app:related_work}

\subsection{Public Datasets for VCE Analysis}
\begin{table*}[t]
\centering

{%
\small
\setlength{\tabcolsep}{0.6mm}

\begin{tabularx}{\textwidth}{
@{}
>{\centering\arraybackslash}p{0.05\textwidth}
>{\raggedright\arraybackslash}p{0.100\textwidth}
>{\centering\arraybackslash}X
>{\centering\arraybackslash}p{0.100\textwidth}
>{\centering\arraybackslash}p{0.080\textwidth}
>{\centering\arraybackslash}p{0.170\textwidth}
>{\centering\arraybackslash}p{0.095\textwidth}
>{\centering\arraybackslash}p{0.120\textwidth}
>{\centering\arraybackslash}p{0.090\textwidth}
>{\centering\arraybackslash}p{0.080\textwidth}
@{}
}
\cmidrule[\heavyrulewidth]{1-10}
\textbf{Year}
&\textbf{Dataset}
&\shortstack{\textbf{Videos}}
&\textbf{Resolution}
&\shortstack{\textbf{Labeled}\\\textbf{Frames}}
&\textbf{Data Regime}
&\shortstack{\textbf{Anomaly}\\(\textbf{\# of classes})}
&\shortstack{\textbf{Landmarks}\\\textbf{/Sections}}
&\textbf{Others}
&\textbf{Access}
\\
\cmidrule[\heavyrulewidth]{1-10}

2017 &KID Project &-- &Variable &\(2448\) &Curated frames & \cmark(9) &\cmark(4 sections) &-- &Request
\\
\cmidrule[0.2pt](lr){1-10}
2020 &CAD-CAP &-- &-- &25,000  &Curated frames &\cmark(3) &\xmark &-- &Request
\\
\cmidrule[0.2pt](lr){1-10}
2021 &Kvasir-Capsule &117 &\(336\times336\) &47,238 &Sparse labeled videos
&\cmark(9) &\cmark(3 landmarks) &2 technical labels &Public
\\
\cmidrule[0.2pt](lr){1-10}
2022 &Rhode Island &424 &\(320\times320\) &5,247,588 &Dense labeled videos &\xmark &\cmark(4 sections) &--  &Public
\\
\cmidrule[0.2pt](lr){1-10}
2023 &SEE-AI &-- &\(576\times576\) &18,481 &Curated frames &\cmark(12) &\xmark &-- &Public
\\
\cmidrule[0.2pt](lr){1-10}
2024 &AI-KODA &-- &\(320\times320\) &2,173 &Sampled frames &\xmark  &\xmark &8 cleanliness &Public
\\
\cmidrule[0.2pt](lr){1-10}
2024 &VCE-AnomalyNet &-- &\(224\times224\) &108,832
&Aggregated frames &\cmark(16) &\xmark &-- &Public
\\
\cmidrule[0.2pt](lr){1-10}
2024 &Capsule Vision  &-- &Variable &58,124 &Curated frames &\cmark(9) &\xmark &-- &Challenge
\\
\cmidrule[0.2pt](lr){1-10}
2025 &Galar &80 &

\(336\times336\)--
\(576\times576\) %

&3,513,539 &Dense labeled videos
&\cmark(15) &\cmark(5 sections/4 landmarks) &5 technical labels &Public
\\
\cmidrule[0.2pt](lr){1-10}
2026 &VideoCAP &240 &\(576\times576\) &7,245,249 &Report-annotated videos &\cmark(11) &\xmark &--&Not stated
\\
\cmidrule[0.2pt](lr){1-10}
2027 &VCEBench (Ours) &90 &\(224\times224\) &3,925,139 &Dense labeled videos &\cmark(12) &\cmark(5 sections) &-- &Public
\\

\cmidrule[\heavyrulewidth]{1-10}
\end{tabularx}
}

\caption{Overview of representative video capsule endoscopy (VCE) datasets.}
\label{tab:vce_datasets}
\end{table*}

\begin{figure*}[t]
\centering
\includegraphics[width=\textwidth]{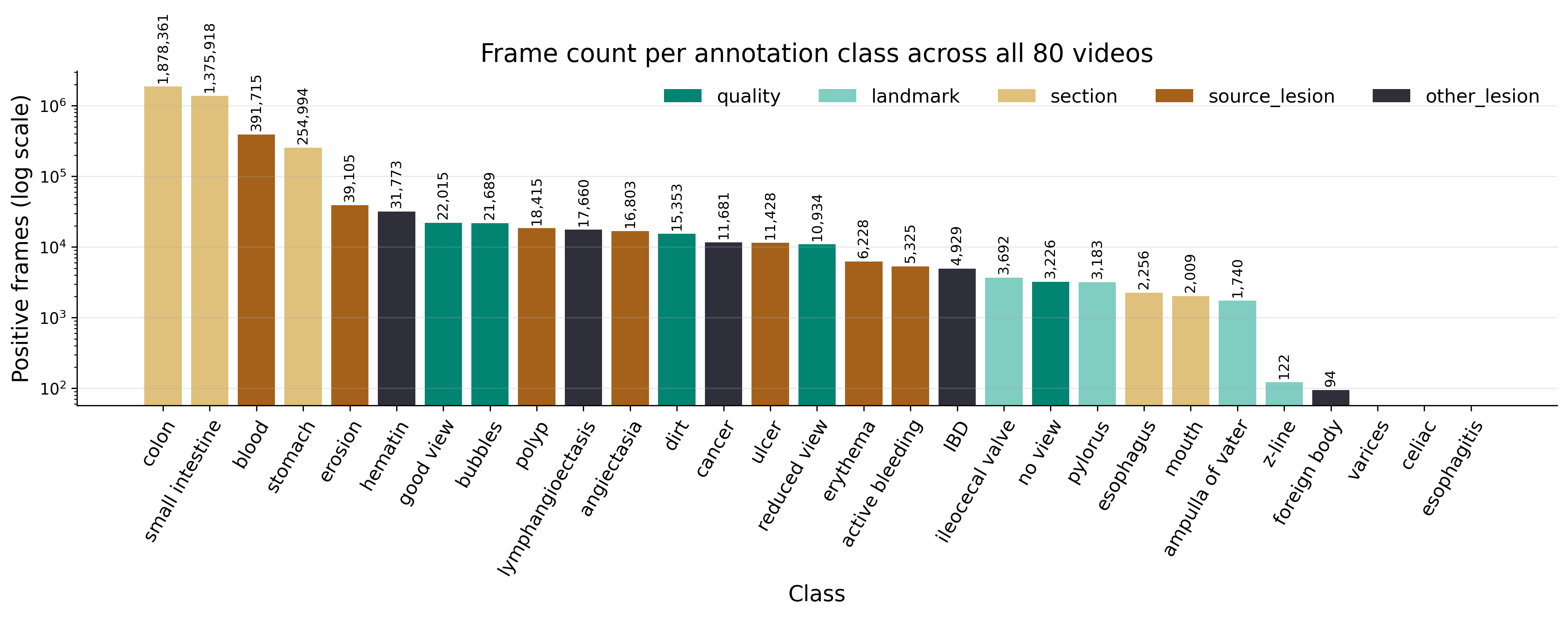}
\caption{
Label distribution of the Galar dataset.
}
\label{fig:Galar}
\end{figure*}
Public VCE resources have gradually evolved from curated image collections toward supervision that preserves increasingly more of the original examination. Early datasets such as the KID Project \cite{koulaouzidis2017kid} and CAD-CAP \cite{leenhardt2020cad} focused on selected images and short clips, establishing the foundations for lesion recognition. Later resources, including SEE-AI \cite{yokote2024small}, VCE-AnomalyNet \cite{thakur2024vce}, and the Capsule Vision 2024 Challenge \cite{handa2024capsule}, broadened pathology coverage while remaining centered on curated frames. Kvasir-Capsule \cite{smedsrud2021kvasir} and AI-KODA \cite{handa2024aikoda} linked annotations with source examinations under sampled supervision. Dense, sequence-preserving annotation emerged with the Rhode Island dataset \cite{charoen2022rhode} for anatomical section localization and Galar \cite{lefloch2025galar} for joint anatomical, pathological, landmark, and technical analysis. More recently, VideoCAP \cite{liu2026divide} introduced report-derived evidence supervision for full-video examination summarization and diagnosis. This progression has expanded VCE research from isolated appearance recognition toward full-examination modeling. Table~\ref{tab:vce_datasets} summarizes the scale, annotation regime, resolution, and accessibility of representative public VCE resources. 

Figure~\ref{fig:Galar} shows the label distribution of Galar. 

\section{GalarPack Serialization and Data-Access Analysis}
\label{app:galarpack_structure}

\begin{algorithm*}[t]
\caption{Pseudocode for building frame and context-block WebDatasets}
\label{alg:wds-building}

\textbf{A. Pseudocode for building \texttt{frame\_wds}}
\begin{algorithmic}

\STATE \textit{Input:} frame images, label CSV files, output size
       \(H_o\times W_o\) (\(H_o=W_o=224\)), JPEG quality \(q\),
       samples per shard \(S_f\);
\STATE \textit{Output:} frame tar shards, frame manifest;

\STATE \textbf{Start}

\STATE Read labels, decode each source frame once, convert it to RGB, resize
       it to \(H_o\times W_o\), JPEG-encode it at quality \(q\), and attach
       its label and metadata;

\STATE \(N_{\mathrm{shard}}^{(f)}
       = \left\lceil N_{\mathrm{frame}} / S_f \right\rceil\);

\STATE Write every \(S_f\) frame samples into one tar shard;

\STATE Write the frame manifest;

\STATE \textbf{End}

\end{algorithmic}

\vspace{0.5em}
\hrule
\vspace{0.5em}

\textbf{B. Pseudocode for building \texttt{context\_block\_wds}}
\begin{algorithmic}

\STATE \textit{Input:} frame images, label CSV files, output size
       \(H_o\times W_o\), JPEG quality \(q\), relative offsets \(\Delta\),
       target-block size \(B_c\), blocks per shard \(S_c\);
\STATE \textit{Output:} context tar shards, target manifest,
       context-block manifest;

\STATE \textbf{Start}

\STATE Read labels, detect continuous segments within each video,
       preprocess each source frame once, and construct temporal context
       blocks using \(\Delta\);

\STATE \(N_{\mathrm{shard}}^{(c)}
       = \left\lceil N_{\mathrm{block}} / S_c \right\rceil\);

\STATE Write every \(S_c\) context blocks into one tar shard;

\STATE Write the target and context-block manifests;

\STATE \textbf{End}

\end{algorithmic}

\end{algorithm*}

\subsection{Input and Output Layout}

GalarPack is generated from the sampled Galar frame directories and their
corresponding study-level CSV metadata. The expected input layout is
\begin{quote}
\begin{footnotesize}
\begin{verbatim}
<RAW_FRAMES_ROOT>/
  1/
    frame_000100.PNG
    frame_000105.PNG
    ...
  2/
    ...

<PROJECT_ROOT>/data_splits/Labels/
  1.csv
  2.csv
  ...
  80.csv
  galar_results.csv
\end{verbatim}
\end{footnotesize}
\end{quote}

The resulting package contains two independently deployable,
WebDataset-style storage views and a set of indexing manifests:
\begin{quote}
\begin{footnotesize}
\begin{verbatim}
<OUTPUT_ROOT>/
  frame_wds/
    all/
      galar-frame-all-000000.tar
      ...

  context_block_wds/
    all/
      galar-context-all-000000.tar
      ...

  metadata/
    all_frame_manifest.csv
    all_target_manifest.csv
    all_context_block_manifest.csv
    all_frame_manifest_parts/
    all_target_manifest_parts/
    all_context_block_manifest_parts/
\end{verbatim}
\end{footnotesize}
\end{quote}

\subsection{Frame-Wise Serialization}

Each sample in \texttt{frame\_wds} is identified by
\begin{quote}
\begin{footnotesize}
\begin{verbatim}
v<video_id:06d>_p<video_pos:08d>
\end{verbatim}
\end{footnotesize}
\end{quote}

and contributes two members to a tar shard. The
\texttt{<sample\_key>.jpg} member stores the sampled frame after RGB
conversion, resizing to \(224\times224\), and JPEG encoding at quality
\(q=90\). The corresponding \texttt{<sample\_key>.npy} member stores an
eight-element \texttt{int32} metadata vector used to reconstruct the sample
identity, source position, and temporal organization. Each shard contains up
to 4096 frame samples. The \texttt{all\_frame\_manifest.csv} file contains one
row per sample and records its tar shard, member key, source frame, and
associated metadata.

\subsection{Temporal Context-Block Serialization}

For each target frame \(x_t\), \texttt{context\_block\_wds} stores the frames
needed to reconstruct the target-anchored clip \(X_t\) defined in the main
text. Each context block is identified by

\begin{quote}
\begin{footnotesize}
\begin{verbatim}
v<video_id:06d>_s<segment_id:04d>
_b<block_id:08d>
\end{verbatim}
\end{footnotesize}
\end{quote}

and contributes three members to a tar shard. The
\texttt{<block\_key>.bin} member stores concatenated JPEG byte strings for
the frames contained in the block. These byte strings use the same RGB
conversion, \(224\times224\) resizing, and JPEG quality \(q=90\) as
\texttt{frame\_wds}. The \texttt{<block\_key>.npz} member
stores byte offsets, local frame positions, target positions, and temporal
index mappings. The \texttt{<block\_key>.json} member records the block
identity, temporal range, halo sizes, offset set \(\Delta\), and temporal
sampling stride \(s\).

For the temporal configuration used in this study, \(L_c=8\), \(s=4\),
\(a=\lfloor L_c/2\rfloor=4\), and \(b=L_c-1-a=3\). The relative-offset set is
\(\Delta=\{-as,\ldots,-s,0,s,\ldots,bs\}\), which gives
\(
\Delta=\{-16,-12,-8,-4,0,4,8,12\}.
\)
A complete interior block contains \(B_c=256\) consecutive prediction
targets, a left halo of \(as=16\) frame positions, and a right halo of
\(bs=12\) frame positions. It therefore stores
\[
B_c+(a+b)s=256+16+12=284
\]
unique frame positions. Each target remains an individual training sample and
is mapped to the \(L_c=8\) local positions specified by \(\Delta\). At video
or segment boundaries, the endpoint-repeat padding used to define \(X_t\) may
map multiple offsets to the same frame, so a boundary block can contain fewer
than 284 unique frames. Each shard contains up to 32 context blocks.

The \texttt{all\_target\_manifest.csv} file maps each prediction target to its
context block and local position. The
\texttt{all\_context\_block\_manifest.csv} file records the location and
temporal extent of each block. The directories ending in
\texttt{\_parts} contain per-shard manifest records used to resume interrupted
packaging runs without rebuilding completed shards. Algorithm~\ref{alg:wds-building} summarizes the packaging procedures.

\subsection{Data-Access Cost}

We decompose data-loading cost into four components: file-system access,
data transfer from storage to host memory, image decoding, and online image
transformation. Let \(N\) denote the number of prediction targets and
\(L_c=|\Delta|\) the number of frames required by each target. In the temporal
configuration used in this study, \(L_c=8\); for frame-wise Class I models,
\(L_c=1\).

\paragraph{Original Galar representation.}
Under the original frame-per-file organization, processing \(N\) targets
requires up to
\(
N L_c
\)
individual source-frame requests. Each request involves path resolution, file
opening, data transfer, image decoding, and runtime resizing. The numbers of
source-file accesses, image decodes, and resize operations therefore all scale
as \(\mathcal{O}(N L_c)\). This access pattern is particularly costly because
the requested frames are distributed across millions of independent files.

\paragraph{\texttt{frame\_wds}.}
The \texttt{frame\_wds} view is intended for frame-wise Class I models, for
which \(L_c=1\), and therefore serves \(N\) logical frame requests. More
generally, assembling target-centered clips from this view would retain
\(N L_c\) logical member requests. In either case, the view consolidates the
source images into a substantially smaller collection of tar shards. This
organization reduces path-resolution, file-opening, and file-system metadata
overhead. Because the stored frames have already been resized to
\(224\times224\), it also reduces the amount of image data transferred per
frame and removes runtime resizing from the basic loading path.

\paragraph{\texttt{context\_block\_wds}.}
Temporal sampling introduces additional redundancy because adjacent targets
have strongly overlapping frame neighborhoods. For a complete interior block
containing \(B_c=256\) targets, independent storage of \(L_c=8\)-frame clips
would materialize
\(
B_c L_c=256\times8=2048
\)
target--context frame associations. The context-block representation stores
the union of these neighborhoods, comprising \(B_c\) target positions, an
\(as=16\)-frame left halo, and a \(bs=12\)-frame right halo:
\(
B_c+(a+b)s=256+16+12=284
\)
unique frames. The resulting block-level reuse factor is
\[
R
=
\frac{B_c L_c}{B_c+(a+b)s}
=
\frac{2048}{284}
\approx 7.21.
\]
Thus, within a complete interior block, each physically stored frame supports
an average of approximately \(7.21\) target--context associations. Equivalently,
the union representation reduces the number of physically materialized frame
occurrences by
\(
1-\frac{284}{2048}
\approx 86.1\%
\)
relative to independently storing all target-centered clips.
The reuse factor characterizes the serialized representation rather than
wall-clock speedup. At runtime, data-access time remains dependent on cache
capacity, target distribution across workers and DDP ranks, the underlying
storage system, and other implementation-specific factors.

\section{Detailed Anomaly-Distribution-Aware Splitting Procedure}
\label{app:anomaly_distribution_split}

Let \(\mathcal{V}\) denote the complete set of 80 Galar videos. For each
video \(v\in\mathcal{V}\), denote its total number of annotated frames by
\(N_v^f\) and the number of frames positive for abnormal-finding category
\(k\in\mathcal{L}_{\mathrm{abn}}\) by \(N_k^f(v)\). For any video subset
\(S\subseteq\mathcal{V}\), define the total number of
frames in \(S\) as
\(
N^f(S)
=
\sum_{v\in S}N_v^f,
\) and the number of frames positive for abnormal-finding category
\(k\in\mathcal{L}_{\mathrm{abn}}\) in \(S\) as
\(N_k^f(S)
=
\sum_{v\in S}N_k^f(v).
\)

Partitioning is performed at the video level to avoid data leakage, and we
distinguish category coverage from frame-level prevalence. The number of videos
containing category \(k\) in subset \(S\) is
\(
C_k(S)
=
\sum_{v\in S}
\mathbf{1}
\left[
N_k^f(v)>0
\right],
\)
whereas its frame-level prevalence is
\(
p_k(S)
=
\frac{N_k^f(S)}{N^f(S)}.
\)
Thus, \(C_k(S)\) measures video-level representation, whereas
\(p_k(S)\) measures frame-level prevalence within the subset.

\textbf{Anomaly-aware allocation.}
The anomaly-aware allocation stage identifies feasible video-level
partitions by enforcing the target split ratio and preserving
abnormal-finding coverage in both subsets. Each candidate partition is
assessed using the following three constraints.

\textit{Constraint 1: The partition follows an \(8{:}2\) video-level
train--validation ratio without video-level data leakage.}
The complete set is divided into 64 training videos and 16 validation videos,
with each video assigned exclusively to one subset:
\(
|S_{\mathrm{tr}}|=64,
\)
\(|S_{\mathrm{val}}|=16,
\)
\(S_{\mathrm{tr}}
=
\mathcal{V}\setminus S_{\mathrm{val}}.
\)
This assignment is implemented in
Lines~\ref{algline:sample-val}--\ref{algline:set-train} of
Algorithm~\ref{alg:anomaly_distribution_split}.

\textit{Constraint 2: Every abnormal-finding category is retained in the
training subset so that it can contribute to model optimization.}
A candidate partition is feasible only if each category occurs in at least
one training video:
\(
C_k(S_{\mathrm{tr}})>0,
\
\forall k\in\mathcal{L}_{\mathrm{abn}}.
\)
The category-level counts are computed in
Line~\ref{algline:compute-counts}, and candidates violating this constraint
are rejected in Line~\ref{algline:check-train-coverage} of
Algorithm~\ref{alg:anomaly_distribution_split}.

\textit{Constraint 3: The validation subset retains broad
abnormal-finding coverage so that performance can be evaluated across
diverse categories.}
For any subset \(S\), define the abnormal-finding coverage ratio as
\(
\rho_c(S)
=
\frac{1}{|\mathcal{L}_{\mathrm{abn}}|}
\sum_{k\in\mathcal{L}_{\mathrm{abn}}}
\mathbf{1}
\left[
C_k(S)>0
\right].
\)
A feasible candidate must satisfy
\(
\rho_c(S_{\mathrm{val}})\geq\tau,
\
\tau=0.80.
\)
In this setting, \(|\mathcal{L}_{\mathrm{abn}}|=12\), this threshold requires at
least \(\lceil0.80\times12\rceil=10\) categories in the validation subset.
The coverage ratio is computed in
Line~\ref{algline:compute-coverage}, and candidates with insufficient
coverage are rejected in Line~\ref{algline:check-val-coverage} of
Algorithm~\ref{alg:anomaly_distribution_split}.

\textbf{Distribution-aware refinement.}
Among candidates satisfying all three constraints, distribution-aware
refinement selects the partition that most closely aligns the category-wise
abnormal-finding prevalence profiles of the training and validation subsets
while maintaining the intended frame-level allocation. To account for class
imbalance, each category receives a frequency-aware weight, and each feasible
candidate is evaluated using two complementary objective terms.

Each abnormal-finding category is assigned an inverse-square-root weight
based on its dataset-level positive-frame count:
\[
w_k
=
\lambda\,m_k\,
\min\!\left\{
\max\!\left\{
\sqrt{\frac{\tilde{N}^f}{N_k^f(\mathcal{V})}},\,0.5
\right\},\,5
\right\},
\]
where \(\tilde{N}^f\) is the median of \(N_k^f(\mathcal{V})\) over all
categories, \(\lambda=8\) balances the two objective terms, and \(m_k=2.5\)
for six categories designated as rare (\textit{cancer},
\textit{foreign body}, \textit{IBD}, \textit{active bleeding},
\textit{ulcer}, and \textit{angiectasia}) and \(m_k=1\) otherwise. This
weighting increases the influence of categories with fewer positive frames.
The dataset-level counts and weights are computed in
Lines~\ref{algline:dataset-counts}--\ref{algline:weights} of
Algorithm~\ref{alg:anomaly_distribution_split}.

\textit{Objective 1: The partition minimizes the weighted discrepancy
between the category-wise abnormal-finding prevalence profiles of the
training and validation subsets.}
For each feasible candidate, define
\[
\Phi_d
=
\sum_{k\in\mathcal{L}_{\mathrm{abn}}}
w_k
\left|
p_k(S_{\mathrm{tr}})
-
p_k(S_{\mathrm{val}})
\right|.
\]
A smaller \(\Phi_d\) indicates closer category-wise frame-level prevalence
between the two subsets. The prevalence values and weighted discrepancy are
computed in
Lines~\ref{algline:compute-prev}--\ref{algline:compute-discrepancy} of
Algorithm~\ref{alg:anomaly_distribution_split}.

\textit{Objective 2: The partition keeps the validation frame proportion
close to the target \(20\%\) despite variations in video length.}
Because a fixed \(64/16\)-video split need not yield an exact \(80{:}20\)
frame allocation, define the frame-ratio deviation as
\[
\Phi_f
=
\left|
\frac{N^f(S_{\mathrm{tr}})}{N^f(\mathcal{V})}
-
0.80
\right|
+
\left|
\frac{N^f(S_{\mathrm{val}})}{N^f(\mathcal{V})}
-
0.20
\right|.
\]
This quantity is computed in
Line~\ref{algline:compute-frame-ratio} of
Algorithm~\ref{alg:anomaly_distribution_split}.

Together, the three anomaly-aware constraints define the feasible search
space, while the two distribution-aware objective terms determine the
preferred partition. Since \(|\mathcal{V}|=80\), the final split is obtained
from
\[
\begin{aligned}
\min_{S_{\mathrm{val}}\subset\mathcal{V}}
\quad
&J(S_{\mathrm{val}})
=
\Phi_d+\Phi_f
\\
\text{s.t.}
\quad
&|S_{\mathrm{val}}|=16,
\qquad
S_{\mathrm{tr}}
=
\mathcal{V}\setminus S_{\mathrm{val}},
\\
&C_k(S_{\mathrm{tr}})>0,
\quad
\forall k\in\mathcal{L}_{\mathrm{abn}},
\\
&\rho_c(S_{\mathrm{val}})\geq\tau.
\end{aligned}
\]

We approximate this constrained optimization through stochastic search over candidate video-level partitions. The feasible
partition with the lowest objective value is retained. In the implementation, the coverage requirements are enforced through large penalty terms added to \(J\), together with a penalty on any category with no more training than validation frames; the selected split contains all 12 abnormal-finding categories in both subsets and incurs none of these penalties.
Overall, anomaly-aware allocation enforces the predefined video-level
allocation and abnormal-finding coverage requirements, whereas
distribution-aware refinement reduces category-wise prevalence discrepancy
and frame-ratio deviation within the feasible set. Their combination produces a video-level development split that maximizes
the use of the limited number of independent patient examinations for
training while preserving broad validation coverage.

\begin{algorithm}[t]
\caption{Anomaly-Distribution-Aware Video-Level Split}
\label{alg:anomaly_distribution_split}

\begin{algorithmic}[1]

\REQUIRE Video set \(\mathcal{V}\), abnormal-finding set
\(\mathcal{L}_{\mathrm{abn}}\), threshold \(\tau=0.80\), and trials \(M\)

\ENSURE Best feasible split \((S_{\mathrm{tr}}^*,S_{\mathrm{val}}^*)\)

\STATE Compute \(N_v^f\) and \(N_k^f(v)\) for every
\(v\in\mathcal{V}\) and \(k\in\mathcal{L}_{\mathrm{abn}}\)
\label{algline:video-counts}

\STATE Compute \(N^f(\mathcal{V})\) and \(N_k^f(\mathcal{V})\) for every
\(k\in\mathcal{L}_{\mathrm{abn}}\)
\label{algline:dataset-counts}

\STATE Compute the weights \(w_k\)
\label{algline:weights}

\STATE Initialize \(J^*\leftarrow\infty\)

\STATE Initialize
\((S_{\mathrm{tr}}^*,S_{\mathrm{val}}^*)
\leftarrow(\emptyset,\emptyset)\)

\FOR{\(m=1\) to \(M\)}

    \STATE Randomly sample 16 videos as \(S_{\mathrm{val}}\)
    \label{algline:sample-val}

    \STATE Set
    \(S_{\mathrm{tr}}\leftarrow
    \mathcal{V}\setminus S_{\mathrm{val}}\)
    \label{algline:set-train}

    \STATE Compute \(N^f(\cdot)\), \(N_k^f(\cdot)\), and
    \(C_k(\cdot)\) for both subsets
    \label{algline:compute-counts}

    \IF{\(C_k(S_{\mathrm{tr}})=0\) for any
    \(k\in\mathcal{L}_{\mathrm{abn}}\)}
    \label{algline:check-train-coverage}
        \STATE \textbf{continue}
    \ENDIF

    \STATE Compute \(\rho_c(S_{\mathrm{val}})\)
    \label{algline:compute-coverage}

    \IF{\(\rho_c(S_{\mathrm{val}})<\tau\)}
    \label{algline:check-val-coverage}
        \STATE \textbf{continue}
    \ENDIF

    \STATE Compute \(p_k(\cdot)\) for both subsets and all
    \(k\in\mathcal{L}_{\mathrm{abn}}\)
    \label{algline:compute-prev}

    \STATE Compute the weighted discrepancy \(\Phi_d\)
    \label{algline:compute-discrepancy}

    \STATE Compute the frame-ratio deviation \(\Phi_f\)
    \label{algline:compute-frame-ratio}

    \STATE Evaluate \(J\leftarrow\Phi_d+\Phi_f\)
    \label{algline:evaluate-objective}

    \IF{\(J<J^*\)}
        \STATE \(J^*\leftarrow J\)
        \STATE
        \((S_{\mathrm{tr}}^*,S_{\mathrm{val}}^*)
        \leftarrow
        (S_{\mathrm{tr}},S_{\mathrm{val}})\)
        \label{algline:update-best}
    \ENDIF

\ENDFOR

\IF{\(S_{\mathrm{val}}^*=\emptyset\)}
    \RETURN \textsc{Failure}
\ENDIF

\RETURN \((S_{\mathrm{tr}}^*,S_{\mathrm{val}}^*)\)

\end{algorithmic}
\end{algorithm}
\textbf{Stability of the stochastic search.}
We repeated the search with ten random seeds and compared the validation share of each finding with that obtained under random 64/16 video-level partitions. Table~\ref{tab:split-seed-robustness} summarizes the comparison. The search yields consistent allocations for some findings, such as \textit{blood} (\(17.3\)--\(23.2\%\) versus \(3.7\)--\(41.6\%\) under random partitioning) and \textit{angiectasia} (\(20.2\)--\(25.3\%\) versus \(2.0\)--\(61.7\%\)), whereas others, such as \textit{erosion} and \textit{ulcer}, remain variable.

\begin{table}[t]
\centering
{%
\small
\setlength{\tabcolsep}{1mm}
\begin{tabular}{@{}lccccc@{}}
\toprule
\textbf{Finding} & \textbf{Videos} & \textbf{Frames} & \textbf{Random} & \textbf{Search} & \textbf{Ours} \\
\midrule
\textit{blood} & 51 & 391,715 & 3.7--41.6 & 17.3--23.2 & 17.6 \\
\textit{erosion} & 45 & 39,105 & 1.6--57.6 & 6.4--42.3 & 18.8 \\
\textit{hematin} & 22 & 31,773 & 0.4--58.0 & 3.6--27.1 & 27.1 \\
\textit{polyp} & 33 & 18,415 & 1.7--49.0 & 3.6--27.6 & 6.5 \\
\textit{ulcer} & 16 & 11,428 & 0.1--53.8 & 3.6--45.6 & 5.4 \\
\textit{angiectasia} & 41 & 16,803 & 2.0--61.7 & 20.2--25.3 & 21.2 \\
\textit{active bleeding} & 13 & 5,325 & 0.0--65.0 & 1.6--24.8 & 24.8 \\
\textit{IBD} & 4 & 4,929 & 0.0--56.6 & 17.4--45.2 & 23.5 \\
\textit{erythema} & 30 & 6,228 & 1.9--54.0 & 1.6--25.1 & 19.1 \\
\textit{lymphangioectasis} & 39 & 17,660 & 1.4--52.8 & 14.4--45.1 & 37.8 \\
\textit{foreign body} & 4 & 94 & 0.0--66.0 & 1.1--33.0 & 1.1 \\
\textit{cancer} & 3 & 11,681 & 0.0--99.6 & 0.0--0.4 & 0.0 \\
\bottomrule
\end{tabular}
}
\caption{Share (\%) of each finding's frames allocated to validation. Random: 5th--95th percentile over random
64/16 video-level partitions. Search: range over ten seeds of the stochastic search. Ours: the VCEBench split.}
\label{tab:split-seed-robustness}
\end{table}
\section{Detailed Multi-Level Evaluation Protocol}
\label{app:multi_level_evaluation}

Let \(S\subseteq\mathcal{V}\) denote the video subset under evaluation. Each
video \(v\in S\) contains \(L_v\) frames
\((x_{v,1},\ldots,x_{v,L_v})\), where
\(t\in\{1,\ldots,L_v\}\) is the frame index within the video, and
\(
N^{\mathrm f}(S)=\sum_{v\in S}L_v
\)
denotes the total number of evaluated frames.
\subsection{Anomaly Recognition}
\subsubsection{Frame-level evaluation.}
For each frame \(x_{v,t}\), the binary anomaly label is
\(y_{v,t}^{a}\in\{0,1\}\), and the model outputs an anomaly score
\(q_{v,t}^{a}\in[0,1]\). At threshold \(\tau_a\), the binary prediction is
\(
\hat{y}_{v,t}^{a}(\tau_a)
=
\mathbf{1}
\left[
q_{v,t}^{a}\geq\tau_a
\right].
\)
Let \(\mathrm{TP}\), \(\mathrm{FP}\), \(\mathrm{TN}\), and \(\mathrm{FN}\)
denote the resulting frame-level counts. The evaluation metrics are defined
as follows:
\begin{itemize}

\item \textbf{AUPRC:}
\(
\mathrm{AUPRC}
=
\int_{0}^{1}
\mathrm{Prec}(\rho)\,d\rho.
\)

\item \textbf{AUROC:}
\(
\mathrm{AUROC}
=
\int_{0}^{1}
\mathrm{TPR}(u)\,du.
\)

\item \textbf{F1 score:}
\(
\mathrm{F1}(\tau_a)
=
\frac{2\mathrm{TP}}
     {2\mathrm{TP}+\mathrm{FP}+\mathrm{FN}}.
\)

\item \textbf{Sensitivity:}
\(
\mathrm{Sens}(\tau_a)
=
\frac{\mathrm{TP}}
     {\mathrm{TP}+\mathrm{FN}}.
\)

\item \textbf{Specificity:}
\(
\mathrm{Spec}(\tau_a)
=
\frac{\mathrm{TN}}
     {\mathrm{TN}+\mathrm{FP}}.
\)

\item \textbf{Balanced accuracy:}
\(
\mathrm{BAcc}(\tau_a)
=
\frac{
\mathrm{Sens}(\tau_a)
+
\mathrm{Spec}(\tau_a)
}{2}.
\)

\end{itemize}
Here, \(\mathrm{Prec}(\rho)\) denotes precision at recall
\(\rho=\mathrm{Sens}(\tau_a)\), and
\(\mathrm{TPR}(u)\) denotes the true-positive rate at false-positive rate
(FPR) \(u=1-\mathrm{Spec}(\tau_a)\).
Given the rarity of anomaly-positive frames, the checkpoint with the highest
validation frame-level AUPRC is retained. For the selected checkpoint, the
operating threshold is selected on the Galar validation set as
\[
\tau_a^{*}
=
\underset{\tau_a\in[0,1]}{\arg\max}
\ \mathrm{F1}(\tau_a).
\]
This threshold is used for F1 score, sensitivity, specificity, and balanced
accuracy, and is kept fixed for cross-dataset evaluation.

\subsubsection{Event-level evaluation.}
The protocol converts frame-level anomaly scores \(q_{v,t}^{a}\) into
predicted anomaly events.

\textit{Ground-truth events.}
For each video, let
\(t_1<\cdots<t_m\) denote the frame indices satisfying
\(y_{v,t_i}^{a}=1\). Successive positive frames are grouped into the same
event when
\(
t_{i+1}-t_i
\leq
G_g,
\
G_g=500.
\)
The gap allowance joins brief interruptions in the positive labels. Each
resulting event is represented by the closed frame interval from its first
to its last positive frame. The ground-truth event set for video \(v\) is
denoted by \(\mathcal{E}_v\).

\textit{Predicted events.}
Frame-level anomaly scores are first smoothed within each video:
\(
\bar{q}_{v,t}^{a}
=
\frac{1}{\lvert\mathcal{W}_{v,t}\rvert}
\sum_{j\in\mathcal{W}_{v,t}}
q_{v,j}^{a},
\)
where
\(
\mathcal{W}_{v,t}
=
\left\{
j\in\{1,\ldots,L_v\}:
\lvert j-t\rvert\leq(W_a-1)/2
\right\}
\)
is a centered window with \(W_a=31\), truncated at video boundaries.
This operation reduces local score fluctuations and is used for offline
full-examination evaluation.

Let \(t'_1<\cdots<t'_{m'}\) denote the frame indices satisfying
\(
\bar{q}_{v,t'_i}^{a}
\geq
\tau_c,
\
\tau_c=0.2.
\)
These frames are designated as candidate-positive frames. The candidate
threshold \(\tau_c\) is used only for event proposal generation.
Successive candidate-positive frames are grouped into the same predicted
event when
\(
t'_{i+1}-t'_i
\leq
G_p,
\
G_p=500.
\)
Each merged prediction is represented by the closed frame interval from its
first to its last candidate-positive frame. Merged intervals containing
fewer than five frames are discarded. The remaining predicted-event set is
denoted by \(\widehat{\mathcal{E}}_v\).

\textit{Event scoring and matching.}
Let \(\operatorname{Top}_{5}(\hat{e})\) denote the indices of the five
frames with the largest smoothed anomaly scores within predicted event
\(\hat{e}\). Its event score is
\(
q_{\hat{e}}^{a}
=
\frac{1}{5}
\sum_{t\in\operatorname{Top}_{5}(\hat{e})}
\bar{q}_{v,t}^{a}.
\)
Top-5 averaging reduces sensitivity to isolated score peaks without
averaging over the complete merged interval. At event-score threshold
\(\tau_e\), the retained prediction set is
\(
\widehat{\mathcal{E}}_v(\tau_e)
=
\left\{
\hat{e}\in\widehat{\mathcal{E}}_v:
q_{\hat{e}}^{a}\geq\tau_e
\right\}.
\)
Predicted events are processed in increasing order of their start frames.
Each prediction is matched to the earliest unmatched ground-truth event
with a nonempty temporal-interval overlap. Matching is performed within each
video, and each predicted or ground-truth event can participate in at most
one match.

\textit{Event-level metrics.}
Let
\(
N^{\mathrm e}(S)
=
\sum_{v\in S}
\lvert\mathcal{E}_v\rvert
\)
denote the total number of ground-truth events,
\(N_{\mathrm{M}}(\tau_e)\) the number of matched events, and
\(N_{\mathrm{FP}}(\tau_e)\) the number of unmatched predicted events,
summed over \(S\). The metrics are defined as follows:
\begin{itemize}

\item \textbf{EventRecall}:
\(
\mathrm{ER}(\tau_e)
=
\frac{N_{\mathrm{M}}(\tau_e)}
     {N^{\mathrm e}(S)}.
\)
The overall EventRecall retains all events produced by the fixed
candidate-event construction.

\item \textbf{EventRecall@\(c\)FP/video}: Event recall under a fixed false-positive burden.
\[
\mathrm{FPV}(\tau_e)
=
\frac{N_{\mathrm{FP}}(\tau_e)}
     {\lvert S\rvert},
\]
\[
\begin{aligned}
\mathrm{ER@}c\mathrm{FPV}
&=
\max_{\tau_e:\,
\mathrm{FPV}(\tau_e)\leq c}
\mathrm{ER}(\tau_e),
\\
&\hspace{2.5em}
c\in\{1,3,5\}.
\end{aligned}
\]
The threshold sweep uses all unique event scores and includes the all-event
and no-event endpoints. Ties in event recall are resolved in favor of the
higher threshold.

\item \textbf{ReviewBurden@EventRecall\(\geq95\%\)}:
\(
\mathrm{RB}(\tau_e)
=
\frac{N_{\mathrm{cov}}(\tau_e)}
     {N^{\mathrm f}(S)},
\)
where \(N_{\mathrm{cov}}(\tau_e)\) is the total number of frames covered by
the union of retained event intervals, with the union computed separately
within each video. The minimum review burden at \(95\%\) event recall is
\[
\mathrm{RB}_{95}
=
\min_{\substack{\tau_e:\\
\mathrm{ER}(\tau_e)\geq0.95}}
\mathrm{RB}(\tau_e).
\]
The metric is reported as \(\mathrm{N/A}\) when the target recall is
unattainable.

\end{itemize}

\textit{Protocol parameters.}
The event-construction configuration was selected once through a diagnostic
grid search using ResNet50 predictions on the Galar validation set. The grid
covered the ground-truth gap, smoothing window, candidate threshold,
prediction gap, minimum event support, and event-score aggregation. The
selected configuration was then fixed across all models.

\subsubsection{Video-level evaluation.}
For each video \(v\in S\), the video-level target is positive if at least one
frame is abnormal, and the video-level score is the maximum frame-level
anomaly score:
\(
Y_v^{a}=
\max_{1\leq t\leq L_v}
y_{v,t}^{a},\) and \(
Q_v^{a}=
\max_{1\leq t\leq L_v}
q_{v,t}^{a}.
\)
At video-score threshold \(\tau_v\), the binary decision is
\(\hat{Y}_v^{a}(\tau_v)
=
\mathbf{1}
\left[
Q_v^{a}\geq\tau_v
\right].
\)

\textit{Video-level metrics.}
Let \(N_{\mathrm{TP}}(\tau_v)\), \(N_{\mathrm{FP}}(\tau_v)\),
\(N_{\mathrm{TN}}(\tau_v)\), and \(N_{\mathrm{FN}}(\tau_v)\) denote the
video-level confusion counts at threshold \(\tau_v\). The metrics are
defined as follows:
\begin{itemize}

\item \textbf{AUPRC and AUROC}:
Both metrics are computed from the video-level label--score pairs
\(
\left\{
\left(Y_v^{a},Q_v^{a}\right):
v\in S
\right\}.
\)

\item \textbf{Sensitivity}:
\(
\mathrm{Sens}(\tau_v)
=
\frac{N_{\mathrm{TP}}(\tau_v)}
     {N_{\mathrm{TP}}(\tau_v)
      +N_{\mathrm{FN}}(\tau_v)},
\)

\item \textbf{Specificity}:
\(
\mathrm{Spec}(\tau_v)
=
\frac{N_{\mathrm{TN}}(\tau_v)}
     {N_{\mathrm{TN}}(\tau_v)
      +N_{\mathrm{FP}}(\tau_v)}.
\)

\item \textbf{Specificity@}\allowbreak
\textbf{Sensitivity}\(\geq\alpha\):
For a required sensitivity
\(\alpha\in\{0.95,0.99\}\), define
\(
\Omega_{\alpha}
=
\left\{
\tau_v\in[0,1]:
\mathrm{Sens}(\tau_v)\geq\alpha
\right\}.
\)
The metric is the maximum specificity over the feasible thresholds:
\(
\mathrm{Spec}_{\alpha}
=
\max_{\tau_v\in\Omega_{\alpha}}
\mathrm{Spec}(\tau_v).
\)
It measures the maximum proportion of negative examinations correctly
rejected while satisfying the required sensitivity to positive
examinations.

\item \textbf{VideoExclusionRate}:
The video exclusion rate is the proportion of all examinations assigned a
negative decision:
\[
\begin{aligned}
\mathrm{VER}(\tau_v)
&=
\frac{
N_{\mathrm{TN}}(\tau_v)
+
N_{\mathrm{FN}}(\tau_v)
}{
\lvert S\rvert
}
\\
&=
\frac{1}{\lvert S\rvert}
\sum_{v\in S}
\mathbf{1}
\left[
Q_v^{a}<\tau_v
\right].
\end{aligned}
\]
Unlike specificity, which is conditioned on negative videos, VER measures
the fraction of the complete evaluated set assigned to the low-risk group.

\item \textbf{VideoExclusionRate@}\allowbreak
\textbf{Sensitivity}\(\geq\alpha\):
The metric is the maximum video exclusion rate over
\(\Omega_{\alpha}\):
\[
\mathrm{VER}_{\alpha}
=
\max_{\tau_v\in\Omega_{\alpha}}
\mathrm{VER}(\tau_v),
\qquad
\alpha\in\{0.95,0.99\}.
\]
It quantifies the largest proportion of examinations that can be excluded
from further review while retaining the required sensitivity.

\end{itemize}

\subsubsection{Sensitivity to event-protocol parameters.}
The event-protocol parameters are fixed across all models. To assess their influence, we recomputed the event-level metrics of all 18 models on the Galar validation set while varying the ground-truth merge gap \(G_g\in\{100,250,1000,2000\}\), the smoothing window \(W_a\in\{1,15,61\}\), and both merge gaps jointly (\(G_g=G_p\in\{100,250\}\)), with all other parameters at their default values. Table~\ref{tab:event-protocol-sensitivity} reports Kendall's \(\tau\) between each resulting model ranking and the default ranking. Recall rankings are stable under moderate changes (\(\tau=0.63\)--\(0.91\) for \(G_g\in\{100,250\}\) and \(W_a\in\{15,61\}\)), and X3D-S attains the highest Recall in every setting that includes smoothing. Rankings at fixed false-positive budgets are less stable (\(\tau=0.41\)--\(0.88\)), and all rankings change substantially without smoothing (\(W_a=1\); \(\tau\leq0.13\)) or with \(G_g=2000\) (\(\tau=0.13\)--\(0.55\)). Event-level comparisons should therefore be made under a fixed protocol.

\begin{table}[t]
\centering
{%
\small
\setlength{\tabcolsep}{1.5mm}
\begin{tabular}{@{}lccccc@{}}
\toprule
\textbf{Setting} & \textbf{Events} & \multicolumn{4}{c}{\textbf{Kendall's \(\tau\) vs. default}} \\
\cmidrule(lr){3-6}
& & ER@1 & ER@3 & ER@5 & Recall \\
\midrule
Default & 233 & 1.00 & 1.00 & 1.00 & 1.00 \\
\(G_g{=}100\) & 480 & 0.74 & 0.42 & 0.68 & 0.85 \\
\(G_g{=}250\) & 324 & 0.81 & 0.64 & 0.88 & 0.91 \\
\(G_g{=}1000\) & 154 & 0.63 & 0.51 & 0.33 & 0.75 \\
\(G_g{=}2000\) & 92 & 0.44 & 0.13 & 0.15 & 0.55 \\
\(W_a{=}1\) & 233 & \(-0.02\) & \(-0.27\) & 0.13 & 0.12 \\
\(W_a{=}15\) & 233 & 0.77 & 0.41 & 0.57 & 0.63 \\
\(W_a{=}61\) & 233 & 0.67 & 0.53 & 0.49 & 0.70 \\
\(G_g{=}G_p{=}100\) & 480 & 0.37 & 0.28 & 0.16 & 0.73 \\
\(G_g{=}G_p{=}250\) & 324 & 0.43 & 0.56 & 0.53 & 0.84 \\
\bottomrule
\end{tabular}
}
\caption{Sensitivity of event-level model rankings to the event protocol on the Galar validation set (18 models).
The default setting is \(G_g=G_p=500\) and \(W_a=31\); \(W_a=1\) disables smoothing. Events: number of ground-truth
episodes. ER@\(k\) denotes EventRecall@\(k\)FP/video.}
\label{tab:event-protocol-sensitivity}
\end{table}

\begin{table*}[t]
\centering
{%
\small
\setlength{\tabcolsep}{1mm}

\begin{tabular}{@{}clccccccccc@{}}
\toprule
& \multirow{2}{*}{\textbf{Model}}
& \multirow{2}{*}{\textbf{Threshold}}
& \multicolumn{5}{c}{\textbf{Frame-Level}}
& \multicolumn{2}{c}{\textbf{Event-Level}}
& \multicolumn{1}{c}{\textbf{Video-Level}} \\
\cmidrule(lr){4-8}
\cmidrule(lr){9-10}
\cmidrule(lr){11-11}
& &
& AUPRC$\uparrow$
& AUROC$\uparrow$
& F1$\uparrow$
& Sens.$\uparrow$
& Spec.$\uparrow$
& Accuracy$\uparrow$
& Recall$\uparrow$
& AUPRC$\uparrow$ \\
\midrule

\multirow{8}{*}{%
  \rotatebox[origin=c]{90}{\textbf{Class I}}}
& MobileNetV4-Small
& 0.9807
& 0.5098
& 0.7524
& 0.3069
& 0.1821
& \textbf{0.9994}
& 0.6037
& 0.1908
& 0.9059 \\

& RepViT-M1
& 0.9108
& \underline{0.6743}
& 0.8345
& 0.5471
& 0.3814
& 0.9984
& 0.6815
& 0.3588
& 0.9263 \\

\cdashline{2-11}
\noalign{\vskip 0.4ex}

& VisionMamba-Tiny
& 0.9285
& 0.6206
& 0.8379
& 0.4944
& 0.3378
& 0.9964
& 0.6593
& 0.3282
& 0.9640 \\

& ResNet50
& 0.9857
& 0.6091
& 0.7971
& 0.4253
& 0.2724
& 0.9989
& \underline{0.6963}
& 0.3969
& 0.9548 \\

& Swin-Tiny
& 0.9608
& 0.6700
& 0.8168
& 0.4944
& 0.3319
& 0.9987
& 0.6852
& 0.3817
& 0.9323 \\

& ConvNeXt V2-Tiny
& 0.8100
& \textbf{0.6872}
& 0.8323
& 0.5530
& 0.3922
& 0.9967
& 0.6926
& 0.3969
& 0.9557 \\

& DINOv2-Base
& 0.8300
& 0.6644
& 0.8333
& 0.5582
& 0.3999
& 0.9959
& \textbf{0.7037}
& \textbf{0.4504}
& \textbf{0.9706} \\

& DINOv3-Base
& 0.8706
& 0.6602
& 0.8338
& 0.4291
& 0.2754
& 0.9990
& 0.6741
& 0.3435
& \underline{0.9652} \\

\midrule

\multirow{3}{*}{%
  \rotatebox[origin=c]{90}{\textbf{Class II}}}
& TSM ResNet50
& 0.8868
& 0.6647
& 0.8238
& 0.5173
& 0.3516
& 0.9990
& 0.6926
& 0.3817
& 0.9469 \\

& TDN ResNet50
& 0.7900
& 0.5310
& 0.7588
& 0.4455
& 0.3268
& 0.9826
& 0.6222
& 0.2595
& 0.9112 \\

& Swin-Tiny TCN
& 0.9350
& 0.6514
& \underline{0.8431}
& \textbf{0.6019}
& \textbf{0.4470}
& 0.9952
& 0.6741
& 0.3435
& 0.8514 \\

\midrule

\multirow{7}{*}{%
  \rotatebox[origin=c]{90}{\textbf{Class III}}}
& X3D-S
& 0.9423
& 0.6463
& \textbf{0.8580}
& \underline{0.5685}
& \underline{0.4287}
& 0.9901
& 0.6593
& 0.3740
& 0.8103 \\

& MoViNet-A0
& 0.8866
& 0.6432
& 0.8329
& 0.5169
& 0.3594
& 0.9961
& 0.6815
& \underline{0.4046}
& 0.9432 \\

\cdashline{2-11}
\noalign{\vskip 0.4ex}

& VideoMamba-Tiny
& 0.9000
& 0.6426
& 0.7994
& 0.5372
& 0.3797
& 0.9958
& 0.6741
& 0.3435
& 0.8962 \\

& SlowFast R50
& 0.9975
& 0.2522
& 0.6366
& 0.1408
& 0.0813
& 0.9908
& 0.5296
& 0.0458
& 0.7365 \\

& Video Swin-Tiny
& 0.8300
& 0.5139
& 0.7089
& 0.3584
& 0.2194
& \underline{0.9994}
& 0.6259
& 0.2366
& 0.9073 \\

& UniFormerV2-B
& 0.9200
& 0.4672
& 0.8071
& 0.1844
& 0.1081
& 0.9920
& 0.5519
& 0.0916
& 0.8830 \\

& VideoMAE V2-B
& 0.8000
& 0.5349
& 0.7630
& 0.3594
& 0.2236
& 0.9974
& 0.6259
& 0.2519
& 0.9201 \\

\bottomrule
\end{tabular}
}

\caption{Cross-dataset anomaly-recognition results on the annotated portions
of Kvasir-Capsule. Bold and underlined values denote the best and
second-best results, respectively, based on unrounded values.}
\label{tab:anomaly-classification-kvasir}
\end{table*}
\subsection{Anatomical Section Classification}

\subsubsection{Frame-level evaluation.}
For each frame \(x_{v,t}\), the anatomical section label is
\(
y_{v,t}^{s}
\in
\{0,\ldots,K_{\mathrm{sec}}-1\},
\
K_{\mathrm{sec}}
=
\lvert\mathcal{L}_{\mathrm{sec}}\rvert
=
5.
\)
The five classes are \textit{mouth}, \textit{esophagus}, \textit{stomach},
\textit{small intestine}, and \textit{colon}.
Let
\(
\mathcal{K}
=
\{0,\ldots,K_{\mathrm{sec}}-1\}.
\)
The model outputs the class probability \(p_{v,t,k}^{s}\) for each
\(k\in\mathcal{K}\), and the frame-level prediction is
\(
\hat{y}_{v,t}^{s}
=
\underset{k\in\mathcal{K}}{\arg\max}
\;
p_{v,t,k}^{s}.
\)
For each class \(k\), let \(\mathrm{TP}_k\), \(\mathrm{FP}_k\), and
\(\mathrm{FN}_k\) denote the one-vs-rest frame-level counts. The metrics are
defined as follows:
\begin{itemize}

\item \textbf{Macro-F1}:
\(
\mathrm{F1}_k=
\frac{2\mathrm{TP}_k}
     {2\mathrm{TP}_k+\mathrm{FP}_k+\mathrm{FN}_k},
\\
\mathrm{Macro\text{-}F1}=
\frac{1}{K_{\mathrm{sec}}}
\sum_{k\in\mathcal{K}}
\mathrm{F1}_k.
\)

\item \textbf{Macro-Recall}:
\(
\mathrm{Rec}_k
=
\frac{\mathrm{TP}_k}
     {\mathrm{TP}_k+\mathrm{FN}_k},
\\
\mathrm{Macro\text{-}Recall}
=
\frac{1}{K_{\mathrm{sec}}}
\sum_{k\in\mathcal{K}}
\mathrm{Rec}_k.
\)

\item \textbf{Macro one-vs-rest AUROC}:\\
\(
\mathrm{AUROC}_{\mathrm{macro}}
=
\frac{1}{K_{\mathrm{sec}}}
\sum_{k\in\mathcal{K}}
\mathrm{AUROC}_k,
\)\\
where \(\mathrm{AUROC}_k\) is computed by treating class \(k\) as positive
and all remaining classes as negative.

\item \textbf{Multiclass MCC}:
Let \(C_{ij}\) denote the number of frames with target class \(i\) and
predicted class \(j\). Define
\(
N
=
\sum_{i,j\in\mathcal{K}} C_{ij}
=
N^{\mathrm f}(S),\)
 \(N_{\mathrm c}
=
\sum_{k\in\mathcal{K}} C_{kk},\)
\(N_k
=
\sum_{j\in\mathcal{K}} C_{kj},\)
\(\widehat{N}_k
=
\sum_{i\in\mathcal{K}} C_{ik}.
\)
Here, \(N_k\) and \(\widehat{N}_k\) are the numbers of target and predicted
frames of class \(k\), respectively. Further define
\(
D_{\mathrm{t}}
=
N^2-
\sum_{k\in\mathcal{K}}N_k^2, \ 
D_{\mathrm{p}}
=
N^2-
\sum_{k\in\mathcal{K}}\widehat{N}_k^2.
\)
The multiclass Matthews correlation coefficient is
\[
\mathrm{MCC}
=
\frac{
N_{\mathrm c}N-
\displaystyle\sum_{k\in\mathcal{K}}
N_k\widehat{N}_k
}{
\sqrt{D_{\mathrm{t}}D_{\mathrm{p}}}
}.
\]

\end{itemize}

\subsubsection{Segment-level evaluation.}
Segment-level evaluation assesses whether frame-level predictions form
temporally coherent and accurately localized anatomical intervals.
Anatomical sections typically span extended temporal intervals, whereas
isolated frame-level label fluctuations can introduce spurious segments and
boundaries. We therefore apply majority voting to the frame-level
predictions before segment construction.
For a window size \(W_s\), define the target-aligned temporal window for
frame \(x_{v,t}\) as
\(
\mathcal{W}_{v,t}^{s}
=
\left\{
j\in\{1,\ldots,L_v\}:
t-
\left\lfloor
\frac{W_s-1}{2}
\right\rfloor
\leq j
\leq
t+
\left\lceil
\frac{W_s-1}{2}
\right\rceil
\right\}.
\)
The window contains \(W_s\) frames away from the video boundaries and is
truncated otherwise. We use \(W_s=50\).
The filtered prediction is
\(
\bar{y}_{v,t}^{s}
\in
\underset{k\in\mathcal{K}}{\arg\max}
\sum_{j\in\mathcal{W}_{v,t}^{s}}
\mathbf{1}
\left[
\hat{y}_{v,j}^{s}=k
\right].
\)
When several classes receive the same number of votes, the original
prediction \(\hat{y}_{v,t}^{s}\) is retained if it is among the tied
classes; otherwise, the smallest tied class index is selected.

\textit{Predicted segments.}
Within each video, predicted and ground-truth segments are constructed using
the same maximal-interval rule. A predicted segment \(\hat{g}\) is a maximal
interval of consecutive frame indices over which
\(\bar{y}_{v,t}^{s}\) is constant, and its common label is denoted by
\(\hat{k}\). A ground-truth segment \(g\) is defined analogously from
\(y_{v,t}^{s}\).
To rank predicted segments for average-precision computation, each
\(\hat{g}\) is assigned the mean probability of its predicted class:
\(
p_{\hat{g}}^{s}
=
\frac{1}{\lvert\hat{g}\rvert}
\sum_{t\in\hat{g}}
p_{v,t,\hat{k}}^{s}.
\)
To evaluate temporal localization and determine segment matches, temporal
intersection-over-union is defined for a predicted segment \(\hat{g}\) and
a ground-truth segment \(g\) in the same video as
\(
\operatorname{tIoU}(\hat{g},g)
=
\frac{
\lvert\hat{g}\cap g\rvert
}{
\lvert\hat{g}\cup g\rvert
}.
\)
The set operations and cardinalities are defined over frame indices.

\textit{Segment-level metrics.}
 At temporal IoU threshold
\(\theta\), a prediction is counted as a true positive when
\(
\operatorname{tIoU}(\hat{g},g)
\geq
\theta
\). Each ground-truth segment can
be matched at most once. The segment-level metrics are defined as follows:
\begin{itemize}

\item \textbf{mAP@0.5 and mAP@0.75}:
Let \(\mathrm{AP}_k(\theta)\) denote the average precision for class \(k\),
computed from the confidence-ranked segment predictions at temporal IoU
threshold \(\theta\), and let
\(
\mathcal{K}_{+}
=
\left\{
k\in\mathcal{K}:
N_k^{\mathrm{seg}}>0
\right\},
\)
where \(N_k^{\mathrm{seg}}\) is the total number of ground-truth segments of
class \(k\) in \(S\). Then
\(
\mathrm{mAP@}\theta
=
\frac{1}{\lvert\mathcal{K}_{+}\rvert}
\sum_{k\in\mathcal{K}_{+}}
\mathrm{AP}_k(\theta),
\)
with
\(
\theta\in\{0.5,0.75\}.
\)
Classes without ground-truth segments are excluded from the macro average.
These metrics measure confidence-ranked segment detection and localization:
\(\theta=0.5\) permits moderate temporal overlap, whereas
\(\theta=0.75\) requires more precise interval localization.

\end{itemize}

\subsubsection{Boundary-level evaluation.}
Boundary-level evaluation assesses the localization of anatomical
transitions and the consistency of predicted section lengths. Let
\(\mathcal{M}\) denote the set of matched ground-truth and predicted segment
pairs \((g,\hat{g})\) used for boundary evaluation. The following metrics characterize boundary and length accuracy conditional
on successful segment matching.
For any segment \(h\), let \(t_{\mathrm{s}}(h)\) and
\(t_{\mathrm{e}}(h)\) denote its start and end frame indices, respectively.

\begin{itemize}

\item \textbf{Boundary frame error (BFE)}:
For each \((g,\hat{g})\in\mathcal{M}\),
\[
\begin{aligned}
\mathrm{BFE}_{\mathrm{s}}(g,\hat{g})
&=
\left|
t_{\mathrm{s}}(\hat{g})
-
t_{\mathrm{s}}(g)
\right|,
\\
\mathrm{BFE}_{\mathrm{e}}(g,\hat{g})
&=
\left|
t_{\mathrm{e}}(\hat{g})
-
t_{\mathrm{e}}(g)
\right|.
\end{aligned}
\]
Mean BFE \(\pm\) SD and median BFE [IQR] are computed over both the start
and end boundary errors of all matched pairs. BFE directly measures the
frame-index displacement of predicted anatomical transitions, with lower
values indicating more accurate boundary localization. 

\item \textbf{B-Acc@100}:
Let \(\mathcal{B}\) denote the multiset containing both boundary errors
from every pair in \(\mathcal{M}\). Then
\[
\mathrm{B\text{-}Acc@100}
=
\frac{1}{\lvert\mathcal{B}\rvert}
\sum_{b\in\mathcal{B}}
\mathbf{1}
\left[
b\leq100
\right].
\]
B-Acc@100 reports the proportion of matched boundaries localized within
100 frames of the corresponding ground-truth boundary. It provides an
interpretable tolerance-based measure of transition accuracy.

\item \textbf{Normalized section-length error (NSLE)}:
For each matched pair, define
\(
L_g
=
t_{\mathrm{e}}(g)
-
t_{\mathrm{s}}(g)
+
1,
\ 
L_{\hat{g}}
=
t_{\mathrm{e}}(\hat{g})
-
t_{\mathrm{s}}(\hat{g})
+
1.
\)
The normalized section-length error is
\[
\mathrm{NSLE}(g,\hat{g})
=
\frac{
\left|
L_{\hat{g}}-L_g
\right|
}{
L_g
}.
\]
NSLE measures the relative error in the predicted section length. By
normalizing the absolute length difference by the ground-truth length, it
supports comparison across anatomical sections and videos with substantially
different interval lengths. 

\end{itemize}

\begin{figure*}[t]
\centering
\includegraphics[width=\textwidth]{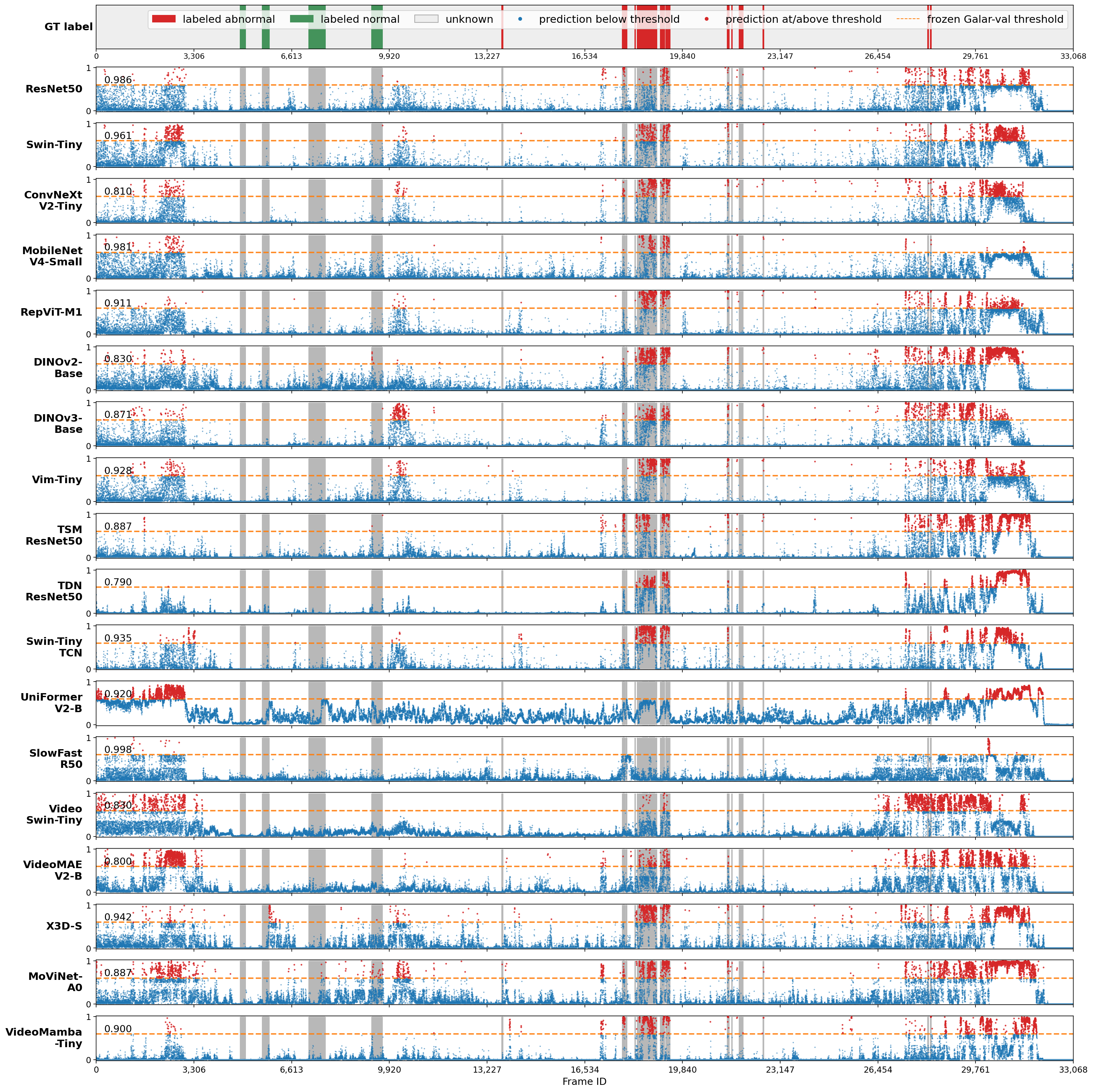}
\caption{
Full-examination prediction timeline on
Kvasir-Capsule. The top row marks annotated abnormal (red), annotated normal
(green), and unannotated (gray) intervals. Each model row shows predictions
below (blue) and at or above (red) the decision threshold fixed on the Galar
validation set. Unannotated intervals are excluded from metric computation.
}
\label{fig:test_timeline}
\end{figure*}

\begin{figure*}[p]
\centering
\includegraphics[
  width=\textwidth,
  height=0.90\textheight,
  keepaspectratio
]{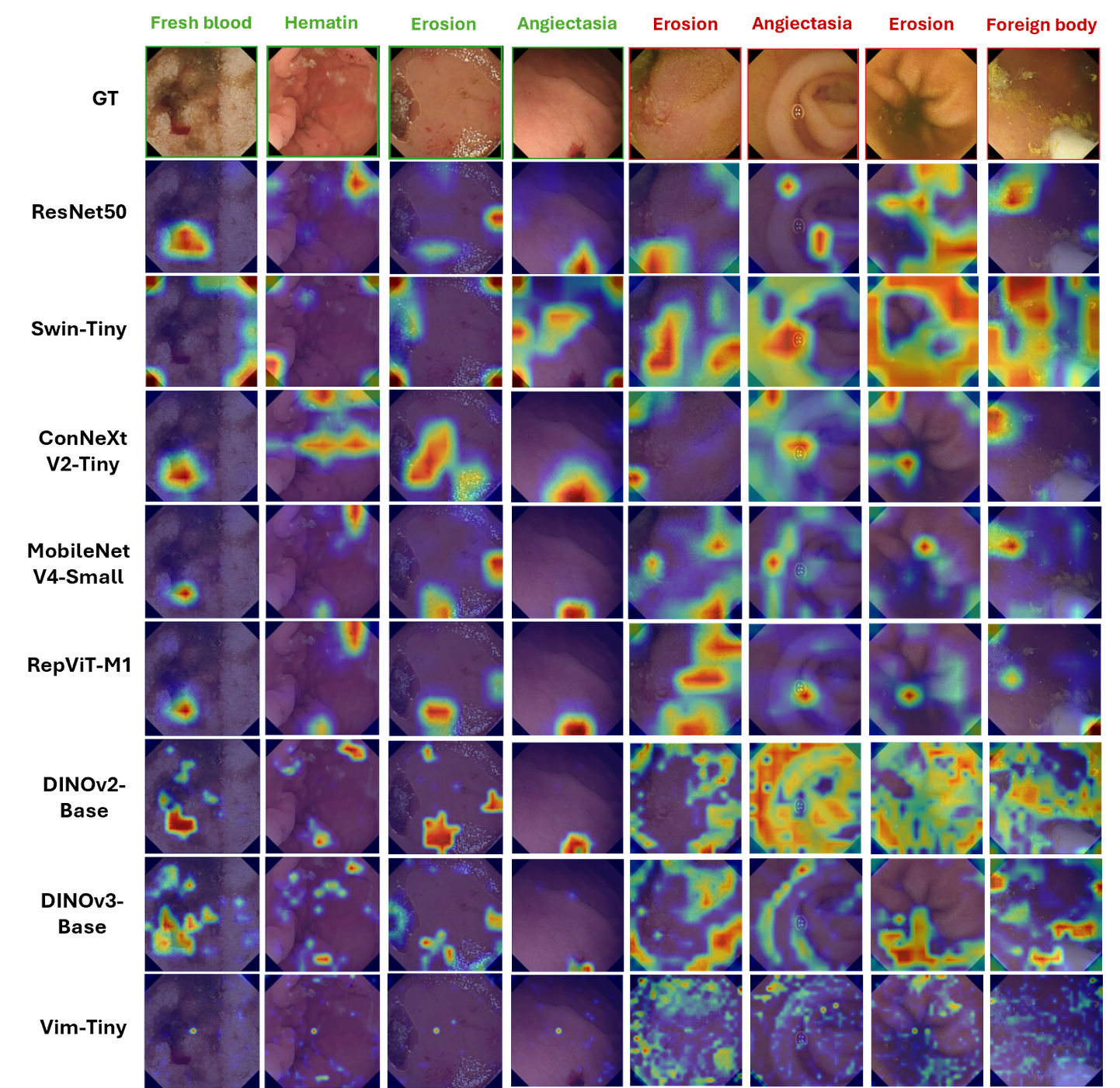}
\end{figure*}

\section{Detailed Cross-Dataset Evaluation on Kvasir-Capsule}
\label{app:kvasir_results}

Densely annotating complete VCE examinations is costly because each video
contains tens of thousands of frames, while pathological findings are sparse,
often subtle, and may be obscured by bubbles, debris, or
rapid viewpoint changes. Some findings also require careful expert
interpretation, leaving few public datasets with dense labels over complete
examinations. We therefore evaluate Galar-trained models on Kvasir-Capsule in two complementary settings: a held-out test on ten examinations that we annotated densely, and an evaluation on the original sparse annotations of 41 videos.

\subsection{Held-Out Test on Densely Annotated Examinations}
\label{app:kvasir_dense}

We selected ten complete Kvasir-Capsule examinations that together contain all nine abnormal-finding categories of the dataset. Every frame was labeled as normal or abnormal in Label Studio by trained annotators and verified by a gastroenterologist with 30 years of experience. The resulting test set comprises 411,600 frames (19,237--87,357 per examination), of which 20,856 (\(5.07\%\)) are abnormal; eight examinations contain abnormal findings, and two are entirely normal. Foreign bodies, which are nearly absent from Galar, were not labeled as anomalies. The ten examinations are a subset of the 41 sparsely annotated videos evaluated in Appendix~\ref{app:kvasir_sparse}.

All models were evaluated without target-domain fine-tuning, using the decision threshold \(\tau_a^{*}\) selected on the Galar validation set. Because the annotations are dense, the event protocol of Appendix~\ref{app:multi_level_evaluation} applies unchanged, yielding 79 ground-truth abnormal episodes, and video-level metrics are computed over complete examinations. Confidence intervals are \(95\%\) percentile intervals from 2,000 video-level bootstrap resamples shared across models.

Table~\ref{tab:anomaly-classification-kvasir-dense} reports the held-out results, and Table~\ref{tab:kvasir-dense-ci} gives the corresponding confidence intervals. Frame AUPRC ranges from \(0.3333\) to \(0.5657\), with a median of \(0.438\) compared with \(0.875\) on the Galar validation set, under a lower anomaly prevalence. Specificity remains between \(0.9808\) and \(0.9992\), whereas sensitivity ranges from \(0.1413\) to \(0.4269\), consistent with conservative threshold transfer. Class~I models hold four of the five highest frame AUPRCs. At the event level, X3D-S and MoViNet-A0 again achieve the highest Recall, at \(0.5190\) and \(0.4937\), although their confidence intervals overlap those of most other models. Model rankings agree moderately between the validation and test sets for frame AUROC and AUPRC (Spearman's \(\rho=0.69\) and \(0.54\)) and weakly for event Recall (\(\rho=0.33\)).

At the video level, 14 of 18 models rank both normal examinations below all eight abnormal ones (Video AUROC of \(1.0\)); MobileNetV4-Small and DINOv2-Base reach \(0.938\), and SlowFast R50 and Video Swin-Tiny reach \(0.875\). With only two normal examinations and an operating threshold selected on the same set, these results are indicative rather than conclusive. ReviewBurden@EventRecall\(\geq95\%\) is not reported because no model reaches \(95\%\) event recall on either the Galar validation set or the held-out test set (maximum Recall of \(0.5365\) and \(0.5190\), respectively); the metric is retained as a target for future models.

\begin{table*}[t]
\centering
{%
\small
\setlength{\tabcolsep}{1mm}
\begin{tabular}{@{}clcccccccccc@{}}
\toprule
& \multirow{2}{*}{\textbf{Model}}
& \multirow{2}{*}{\textbf{Threshold}}
& \multicolumn{5}{c}{\textbf{Frame-Level}}
& \multicolumn{2}{c}{\textbf{Event-Level}}
& \multicolumn{2}{c}{\textbf{Video-Level}} \\
\cmidrule(lr){4-8}
\cmidrule(lr){9-10}
\cmidrule(lr){11-12}
& &
& AUPRC$\uparrow$ & AUROC$\uparrow$ & F1$\uparrow$ & Sens.$\uparrow$ & Spec.$\uparrow$
& ER@3FPV$\uparrow$ & Recall$\uparrow$
& AUROC$\uparrow$ & Spec@Sens$\geq$95\%$\uparrow$ \\
\midrule
\multirow{8}{*}{\rotatebox[origin=c]{90}{\textbf{Class I}}} & MobileNetV4-Small & 0.9807 & 0.4070 & 0.8343 & 0.2541 & 0.1515 & \underline{0.9978} & \underline{0.3418} & 0.4304 & 0.938 & 0.5 \\
 & RepViT-M1 & 0.9108 & 0.4484 & 0.8800 & 0.3766 & 0.2611 & 0.9933 & 0.3038 & 0.4177 & 1.000 & 1.0 \\
 & VisionMamba-Tiny & 0.9285 & 0.4743 & 0.8884 & 0.4323 & 0.3283 & 0.9898 & 0.3038 & 0.4430 & 1.000 & 1.0 \\
 & ResNet50 & 0.9857 & 0.4383 & 0.8698 & 0.3371 & 0.2246 & 0.9942 & 0.2785 & 0.4177 & 1.000 & 1.0 \\
 & Swin-Tiny & 0.9608 & \textbf{0.5657} & 0.9065 & \underline{0.5197} & 0.4082 & 0.9913 & 0.3038 & 0.4177 & 1.000 & 1.0 \\
 & ConvNeXt V2-Tiny & 0.8100 & 0.5565 & 0.8991 & 0.5101 & 0.3952 & 0.9918 & \textbf{0.3544} & 0.4177 & 1.000 & 1.0 \\
 & DINOv2-Base & 0.8300 & 0.5125 & 0.8855 & 0.5021 & \textbf{0.4269} & 0.9854 & 0.3291 & 0.4557 & 0.938 & 0.5 \\
 & DINOv3-Base & 0.8706 & 0.4377 & 0.8954 & 0.3850 & 0.2831 & 0.9900 & 0.3038 & 0.3671 & 1.000 & 1.0 \\
\midrule
\multirow{3}{*}{\rotatebox[origin=c]{90}{\textbf{Class II}}} & TSM ResNet50 & 0.8868 & 0.3874 & 0.8793 & 0.3690 & 0.2878 & 0.9855 & 0.2278 & 0.4430 & 1.000 & 1.0 \\
 & TDN ResNet50 & 0.7900 & 0.4142 & 0.9070 & 0.3476 & 0.2536 & 0.9890 & 0.3291 & 0.4430 & 1.000 & 1.0 \\
 & Swin-Tiny TCN & 0.9350 & 0.4627 & \textbf{0.9195} & 0.4317 & 0.3357 & 0.9883 & 0.3291 & 0.4557 & 1.000 & 1.0 \\
\midrule
\multirow{7}{*}{\rotatebox[origin=c]{90}{\textbf{Class III}}} & X3D-S & 0.9423 & 0.4553 & 0.8894 & 0.4503 & 0.3953 & 0.9808 & 0.3291 & \textbf{0.5190} & 1.000 & 1.0 \\
 & MoViNet-A0 & 0.8866 & 0.3939 & 0.8919 & 0.3951 & 0.3222 & 0.9835 & 0.3291 & \underline{0.4937} & 1.000 & 1.0 \\
 & VideoMamba-Tiny & 0.9000 & \underline{0.5576} & \underline{0.9177} & \textbf{0.5262} & \underline{0.4237} & 0.9900 & 0.3038 & 0.4430 & 1.000 & 1.0 \\
 & SlowFast R50 & 0.9975 & 0.4164 & 0.8102 & 0.2444 & 0.1413 & \textbf{0.9992} & 0.2911 & 0.4557 & 0.875 & 0.0 \\
 & Video Swin-Tiny & 0.8300 & 0.3928 & 0.8610 & 0.3850 & 0.3062 & 0.9848 & 0.3165 & 0.4430 & 0.875 & 0.0 \\
 & UniFormerV2-B & 0.9200 & 0.3333 & 0.8331 & 0.2995 & 0.2175 & 0.9875 & 0.2658 & 0.2785 & 1.000 & 1.0 \\
 & VideoMAE V2-B & 0.8000 & 0.3981 & 0.8487 & 0.3973 & 0.3186 & 0.9848 & 0.3165 & 0.4051 & 1.000 & 1.0 \\
\bottomrule
\end{tabular}
}
\caption{Held-out test results on ten densely annotated Kvasir-Capsule examinations (411,600 frames).
Thresholds are fixed on the Galar validation set. Bold and underlined values denote the best and second-best
frame- and event-level results, respectively, based on unrounded values.}
\label{tab:anomaly-classification-kvasir-dense}
\end{table*}

\begin{table*}[t]
\centering
{%
\small
\setlength{\tabcolsep}{2mm}
\begin{tabular}{@{}clcccc@{}}
\toprule
& \textbf{Model} & Frame AUPRC & Frame AUROC & ER@3FPV & Recall \\
\midrule
\multirow{8}{*}{\rotatebox[origin=c]{90}{\textbf{Class I}}} & MobileNetV4-Small & 0.407 [0.108, 0.660] & 0.834 [0.691, 0.929] & 0.342 [0.218, 0.511] & 0.430 [0.318, 0.603] \\
 & RepViT-M1 & 0.448 [0.222, 0.637] & 0.880 [0.794, 0.939] & 0.304 [0.203, 0.483] & 0.418 [0.312, 0.558] \\
 & VisionMamba-Tiny & 0.474 [0.190, 0.664] & 0.888 [0.792, 0.944] & 0.304 [0.178, 0.478] & 0.443 [0.325, 0.564] \\
 & ResNet50 & 0.438 [0.172, 0.650] & 0.870 [0.766, 0.936] & 0.278 [0.163, 0.489] & 0.418 [0.312, 0.558] \\
 & Swin-Tiny & 0.566 [0.209, 0.787] & 0.907 [0.815, 0.956] & 0.304 [0.187, 0.500] & 0.418 [0.309, 0.562] \\
 & ConvNeXt V2-Tiny & 0.556 [0.234, 0.772] & 0.899 [0.799, 0.959] & 0.354 [0.248, 0.500] & 0.418 [0.274, 0.563] \\
 & DINOv2-Base & 0.512 [0.206, 0.698] & 0.886 [0.810, 0.941] & 0.329 [0.200, 0.526] & 0.456 [0.377, 0.571] \\
 & DINOv3-Base & 0.438 [0.165, 0.598] & 0.895 [0.829, 0.934] & 0.304 [0.190, 0.465] & 0.367 [0.227, 0.506] \\
\midrule
\multirow{3}{*}{\rotatebox[origin=c]{90}{\textbf{Class II}}} & TSM ResNet50 & 0.387 [0.150, 0.539] & 0.879 [0.803, 0.924] & 0.228 [0.127, 0.411] & 0.443 [0.329, 0.575] \\
 & TDN ResNet50 & 0.414 [0.157, 0.601] & 0.907 [0.831, 0.943] & 0.329 [0.244, 0.473] & 0.443 [0.347, 0.571] \\
 & Swin-Tiny TCN & 0.463 [0.308, 0.588] & 0.919 [0.884, 0.940] & 0.329 [0.211, 0.494] & 0.456 [0.340, 0.587] \\
\midrule
\multirow{7}{*}{\rotatebox[origin=c]{90}{\textbf{Class III}}} & X3D-S & 0.455 [0.155, 0.663] & 0.889 [0.809, 0.942] & 0.329 [0.233, 0.492] & 0.519 [0.431, 0.658] \\
 & MoViNet-A0 & 0.394 [0.121, 0.630] & 0.892 [0.792, 0.943] & 0.329 [0.217, 0.476] & 0.494 [0.403, 0.615] \\
 & VideoMamba-Tiny & 0.558 [0.238, 0.772] & 0.918 [0.846, 0.961] & 0.304 [0.190, 0.477] & 0.443 [0.313, 0.597] \\
 & SlowFast R50 & 0.416 [0.039, 0.733] & 0.810 [0.601, 0.938] & 0.291 [0.222, 0.404] & 0.456 [0.386, 0.554] \\
 & Video Swin-Tiny & 0.393 [0.078, 0.622] & 0.861 [0.739, 0.932] & 0.316 [0.200, 0.469] & 0.443 [0.304, 0.574] \\
 & UniFormerV2-B & 0.333 [0.053, 0.611] & 0.833 [0.688, 0.930] & 0.266 [0.197, 0.363] & 0.278 [0.216, 0.368] \\
 & VideoMAE V2-B & 0.398 [0.069, 0.681] & 0.849 [0.688, 0.943] & 0.316 [0.173, 0.470] & 0.405 [0.253, 0.610] \\
\bottomrule
\end{tabular}
}
\caption{Held-out test results with 95\% confidence intervals from 2,000 paired video-level bootstrap resamples.}
\label{tab:kvasir-dense-ci}
\end{table*}

\subsection{Evaluation on Sparse Annotations}
\label{app:kvasir_sparse}

Kvasir-Capsule originally provides sparsely annotated frames from labeled videos. We restricted this evaluation to classes overlapping with Galar and mapped them to a binary anomaly task: \textit{Normal clean mucosa} was treated as normal, while \textit{angiectasia} (\(2.24\%\)), \textit{fresh blood} (\(1.16\%\)), \textit{hematin} (\(0.031\%\)), \textit{erosion} (\(1.31\%\)), \textit{erythema} (\(0.412\%\)), \textit{foreign body} (\(2.01\%\)), \textit{lymphangiectasia} (\(1.53\%\)), \textit{polyp} (\(0.142\%\)), and \textit{ulcer} (\(2.21\%\)) were mapped to the abnormal class. Because unlabeled frames cannot produce false positives, sparse annotations yield optimistic estimates: on the ten densely annotated examinations, the same fixed-threshold protocol gives a median event recall of \(0.40\) with \(0.1\) false-positive events per video under sparse labels, compared with \(0.28\) and \(6.1\) under dense labels.

\subsubsection{Overall Results and Qualitative Analysis}
All models were trained on Galar and evaluated on Kvasir-Capsule without
target-domain fine-tuning. Each model used the decision threshold
\(\tau_a^{*}\) selected on the Galar validation set. Kvasir-Capsule provides
sparse annotations from 41 videos, comprising 38,604 labeled frames, of
which 4,266 are abnormal and 34,338 are normal. All metrics are computed
only from these labeled frames, and unannotated intervals are excluded.
The external set also differs from Galar in acquisition setting and anomaly
composition. Galar combines Olympus and PillCam examinations, whereas
Kvasir-Capsule is Olympus-only. The binary anomaly rate changes moderately,
from \(13.7\%\) in Galar to \(11.05\%\) in the evaluated Kvasir-Capsule
frames, but the distribution of abnormal findings changes substantially.
Foreign body, for example, increases from \(0.003\%\) of all annotated Galar
frames to \(2.01\%\) of the evaluated Kvasir-Capsule frames and \(18.2\%\)
of its abnormal annotations.

Because Kvasir-Capsule is sparsely annotated, the event-construction
protocol is adapted to the labeled source-frame indices. Ground-truth events
are constructed separately for each abnormal-finding category with
\(G_g=100\), while predicted events are formed directly from labeled frames
satisfying
\(
q_{v,t}^{a}\geq\tau_a^{*}
\)
with \(G_p=100\). Predicted events supported by fewer than five
threshold-positive labeled frames are discarded. Rolling smoothing, the
candidate threshold \(\tau_c\), Top-5 event scoring, and the event-score
threshold sweep are omitted. Video labels and scores are likewise derived only from the labeled frames.
Among the 41 videos, 21 contain at least one labeled abnormal frame, while
20 contain only labeled normal frames and serve as annotation-defined
negatives. Video AUPRC therefore measures discrimination over the annotated
content of each video rather than full-examination normality.

Table~\ref{tab:anomaly-classification-kvasir} shows lower frame AUPRC, F1,
and sensitivity than the Galar development baselines, while specificity
remains between \(0.9826\) and \(0.9994\). This pattern is consistent with
conservative threshold transfer: most annotated normal frames remain below
the source-domain threshold, but more target-domain abnormalities are
missed. Strong modern spatial encoders remain highly competitive at the
frame level, with Class~I models occupying five of the six highest AUPRC
positions. Hybrid temporal models also remain competitive at the fixed
operating point. Relative to their paired spatial backbones, all three
hybrid variants improve F1 and sensitivity, while their AUPRC changes are
mixed and their event recall is lower. Their external benefit is therefore
concentrated in threshold-dependent frame metrics. Integrated
spatiotemporal models remain strongly model-dependent. Compact models retain
competitive results, while more expensive video models show no
consistent external-domain gain. 

\begin{figure*}[p]
\centering
\includegraphics[
  width=\textwidth,
  height=0.82\textheight,
  keepaspectratio
]{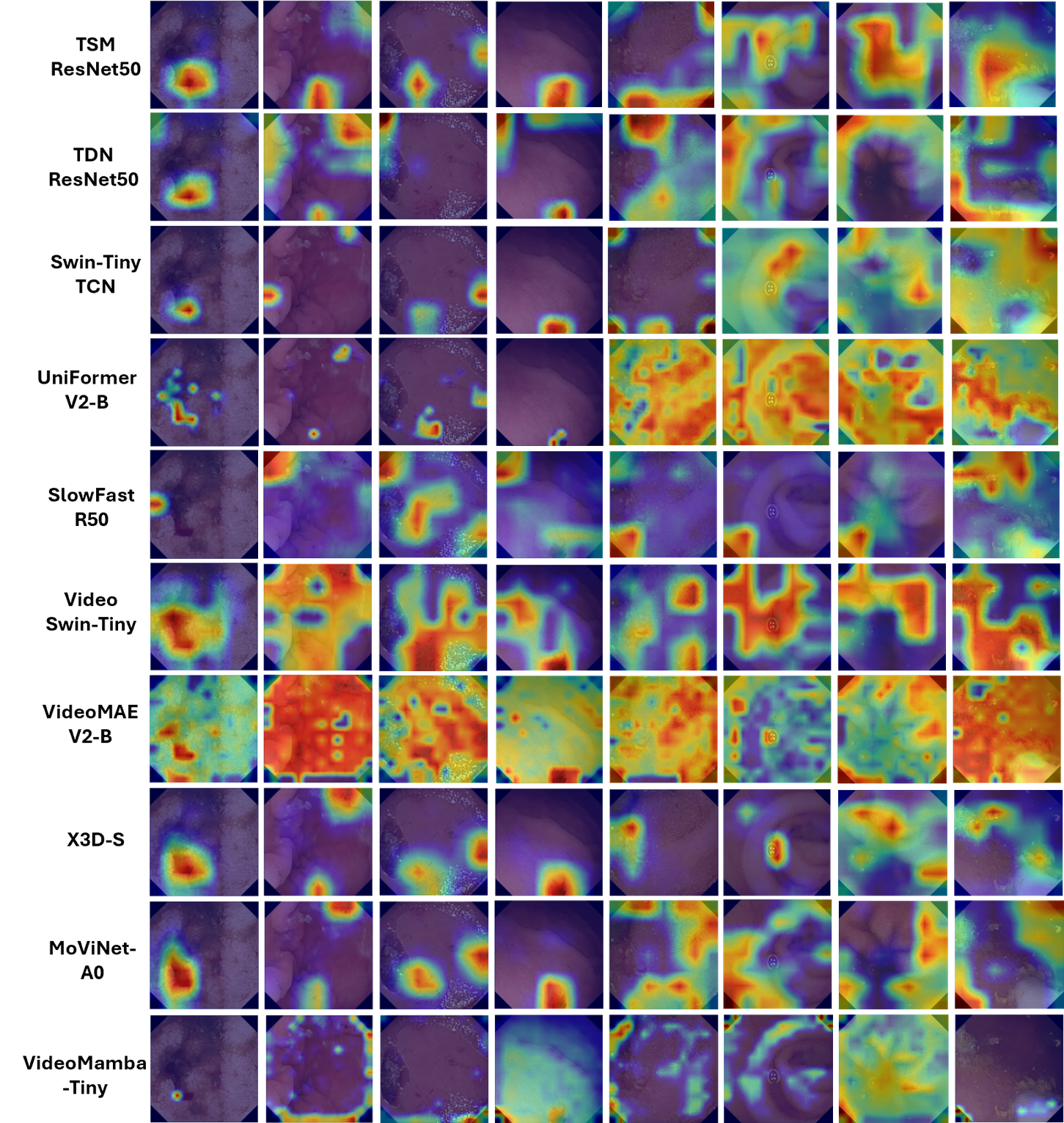}

\caption{Grad-CAM visualizations for representative best- and
worst-performing cross-dataset cases on Kvasir-Capsule. The top row of each part shows the annotated
abnormal frames and finding categories, and the remaining rows show
model-specific activation maps. Green and red headings denote the best- and
worst-performing cases, respectively.}
\label{fig:kvasir_gradcam}
\end{figure*}

Figure~\ref{fig:test_timeline} shows that several model families respond to
the same annotated abnormal intervals. Threshold crossings are often
intermittent, however, producing fragmented detections. Crossings are less
frequent in annotated normal intervals, consistent with the high
specificity. Scores within unknown intervals are not assigned error labels.
The Grad-CAM examples in
Figure~\ref{fig:kvasir_gradcam} provide a complementary spatial
view. Fresh blood, hematin, and clearly localized erosions or angiectasias
often produce compact responses near the finding. Failure cases show more
diffuse responses or stronger activation over folds, highlights, bubbles,
debris, and image boundaries.  Transfer therefore depends on lesion size,
contrast, viewpoint, and surrounding appearance, in addition to anomaly
type. 
\subsubsection{Event-Level Analysis by Anomaly Category and Annotated Event Length}
\begin{figure*}[t]
\centering
\includegraphics[width=0.8\textwidth]{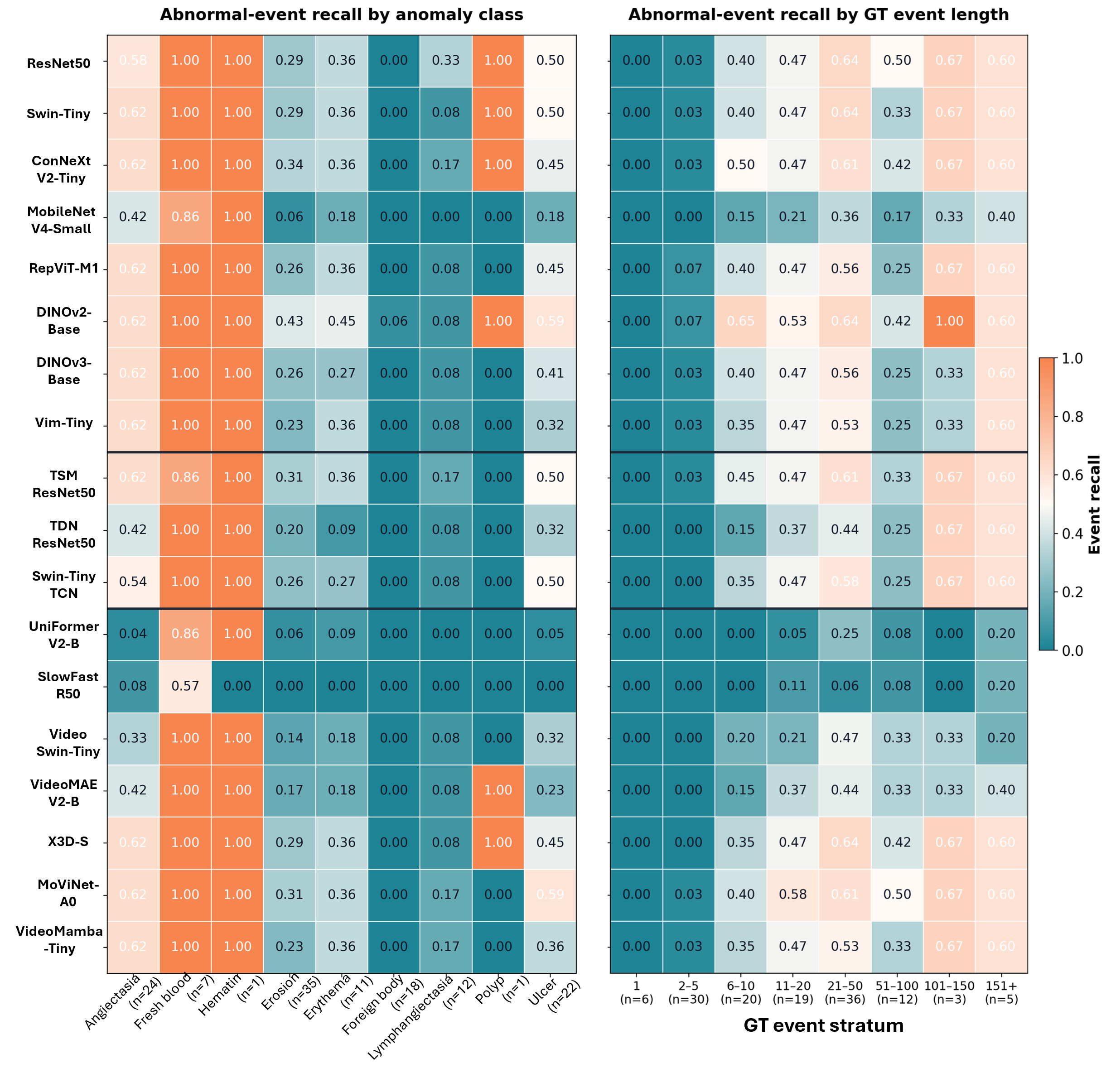}
\caption{
Event Recall on Kvasir-Capsule stratified by abnormal-finding
category (left) and ground-truth event duration (right). Each cell reports
the fraction of ground-truth events overlapped by at least one thresholded
prediction.
}
\label{fig:event recall}
\end{figure*}

The left panel of Figure~\ref{fig:event recall} shows substantial variation
in event recall across anomaly categories. Fresh blood and hematin are
recovered by most models, whereas angiectasia, erosion, erythema, and ulcer
show lower or more variable recall. Foreign body is almost entirely missed,
coinciding with a pronounced category shift: Galar contains only 94
foreign-body frames, while foreign body accounts for \(18.2\%\) of the
abnormal annotations in the evaluated Kvasir-Capsule subset. The right panel shows that short events are
particularly challenging. Of the 131 ground-truth events, 56
(\(42.7\%\)) contain no more than 10 annotated frames. All single-frame
events are missed, and recall for 2--5-frame events remains at or below
\(0.07\). Recall generally improves for events containing 6--50 annotated
frames. Under the overlap-based criterion, longer events provide more
opportunities for a threshold-positive prediction to overlap the
ground-truth interval.

\section{Temporal-Scale Analysis}
\label{app:temporal_scale}

All temporal models in the main experiments use \(L_c=8\) frames at stride \(s=4\), a temporal span of 28 frames. We examine the influence of the temporal scale in three ways.

\textbf{Sampling stride.}
We retrained X3D-S with \(s\in\{1,8\}\) for anomaly recognition and \(s\in\{8,16\}\) for anatomical section classification, covering spans of 7--112 frames, and repeated the stride-4 run to estimate run-to-run variation. Table~\ref{tab:stride-ablation} lists the results. For anomaly recognition, AUPRC, F1, and ER@3FPV change by at most \(0.013\) across strides. Recall is lower at strides 1 and 8 (\(0.4464\) and \(0.4421\)) than at stride 4 (\(0.5365\)), a gap comparable to that between the two stride-4 runs (\(0.0773\)). For anatomical section classification, no metric differs significantly between strides under a paired video-level bootstrap.

\begin{figure*}[t]
\centering
\includegraphics[width=\textwidth]{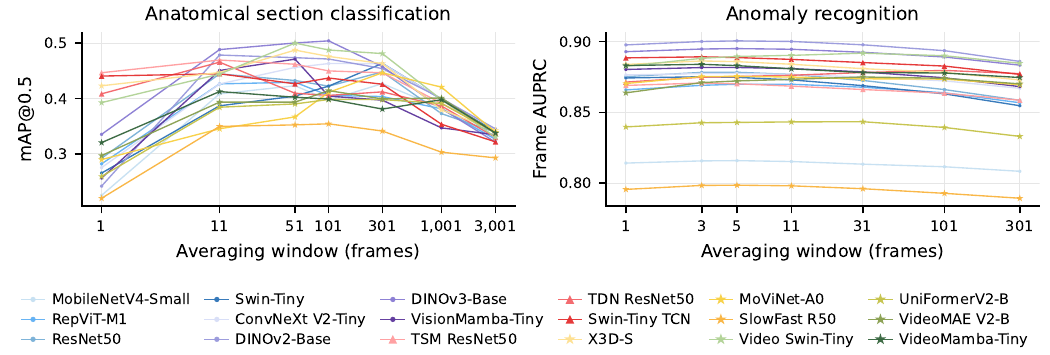}
\caption{
Effect of averaging frame-level predictions over a centered window on section mAP@0.5 (left) and anomaly frame AUPRC (right). Each line shows one of the 18 models; circles, triangles, and stars denote Class~I, II, and III models, respectively. A window of one frame corresponds to the original predictions.}
\label{fig:window-averaging}
\end{figure*}

\textbf{Prediction averaging.}
To probe longer temporal context without retraining, we replaced the frame-level class probabilities of each model with a centered moving average over \(w\) frames within each video and recomputed all metrics for the 18 models. Figure~\ref{fig:window-averaging} shows the effect on section mAP@0.5 and anomaly frame AUPRC. For anatomical section classification, averaging over 11 frames improves mAP@0.5 for all 18 models, and windows of 11--51 frames raise the Class~I mean from \(0.272\) to \(0.439\)--\(0.449\), on par with Class~II (\(0.433\)--\(0.460\)) and above Class~III (\(0.397\)--\(0.413\)), whereas the gains shrink for all classes at windows of 1,001 frames or more. For anomaly recognition, the largest AUPRC gain for any model is \(0.011\), and 13 of 18 models peak at \(w\leq5\).

\textbf{One-sided context.}
Evaluating the stride-4 X3D-S checkpoints with only past frames (offsets \(-28\) to \(0\)) or only future frames (\(0\) to \(28\)) lowers anomaly AUPRC from \(0.884\) to \(0.863\) and \(0.859\), respectively. For anatomical section classification, B-Acc@100 decreases from \(0.733\) to \(0.691\) and \(0.542\), indicating that boundary localization relies on context on both sides of the target frame.

Together, these results suggest that anomaly recognition relies on short-range context, whereas anatomical section classification benefits from context spanning tens of frames, beyond the 8-frame clips used here.

\begin{table}[t]
\centering
{%
\small
\setlength{\tabcolsep}{0.7mm}
\begin{tabular}{@{}lccccc@{}}
\toprule
\multicolumn{6}{@{}l}{\textit{Anomaly recognition}} \\
\textbf{Stride} & \textbf{Span} & AUPRC & F1 & ER@3FPV & Recall \\
\midrule
1 & 7 & 0.8712 & 0.7937 & 0.2876 & 0.4464 \\
4 & 28 & 0.8838 & 0.7973 & 0.3004 & 0.5365 \\
4 (rerun) & 28 & 0.8784 & 0.8007 & 0.2961 & 0.4592 \\
8 & 56 & 0.8840 & 0.8050 & 0.3090 & 0.4421 \\
\midrule
\multicolumn{6}{@{}l}{\textit{Anatomical section classification}} \\
\textbf{Stride} & \textbf{Span} & Macro-F1 & mAP@0.5 & mAP@0.75 & B-Acc@100 \\
\midrule
4 & 28 & 0.7343 & 0.4221 & 0.2863 & 0.7326 \\
4 (rerun) & 28 & 0.7271 & 0.4099 & 0.2885 & 0.7273 \\
8 & 56 & 0.7283 & 0.4347 & 0.2652 & 0.7195 \\
16 & 112 & 0.7325 & 0.3961 & 0.2935 & 0.7073 \\
\bottomrule
\end{tabular}
}
\caption{Temporal-stride ablation with X3D-S (\(L_c=8\)). Span is the temporal extent of the clip in frames.
Stride 4 is the setting of Tables~\ref{tab:anomaly-classification} and~\ref{tab:section-classification}; the rerun
indicates run-to-run variation.}
\label{tab:stride-ablation}
\end{table}

\section{Visual Condition Reliability Analysis}
\label{sec:visual_condition_reliability}

\begin{figure*}[t]
\centering
\includegraphics[width=\textwidth]{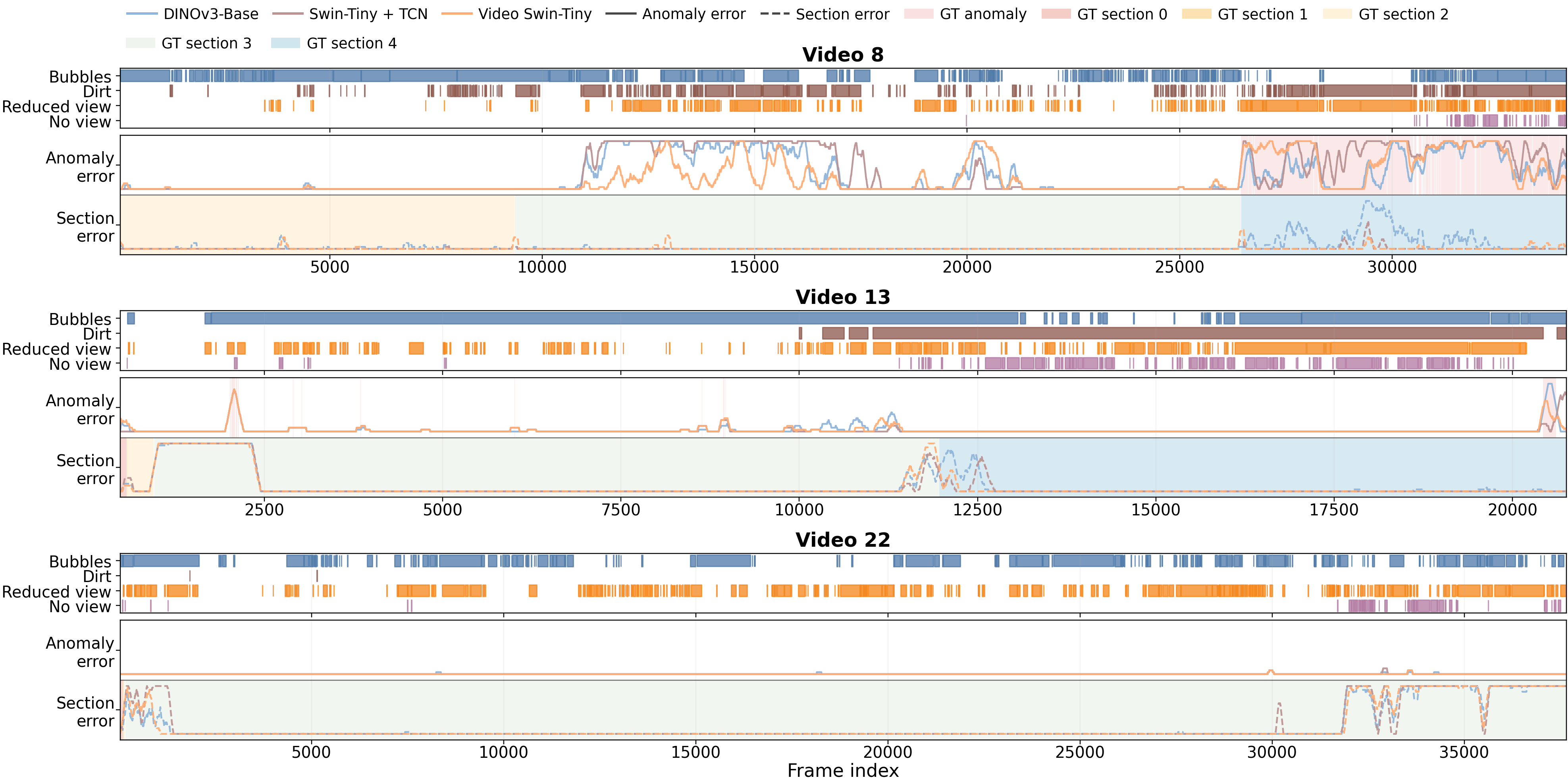}
\caption{
Temporal association between visual conditions and local prediction errors in
validation videos 8, 13, and 22. The upper rows show annotations for bubbles,
dirt, reduced view, and no view. The lower plots show anomaly and anatomical
section errors for DINOv3-Base, Swin-Tiny with TCN, and Video Swin-Tiny.
Error curves are centered moving averages over 25 sampled frames.
Shaded regions indicate ground-truth anomaly intervals and anatomical sections.
}
\label{fig:view}
\end{figure*}

Visual artifacts and limited luminal visibility are common in capsule endoscopy and may affect model reliability beyond aggregate benchmark performance. We therefore examined the temporal association between local prediction errors and four visual conditions annotated in Galar: bubbles, dirt, reduced view, and no view. Galar provides these annotations for six videos, of which videos 8, 13, and 22 were included in our validation set. These videos contained 6,809, 4,056, and 7,529 sampled frames, respectively. For visualization, per-frame errors were smoothed with a centered moving average over 25 sampled frames. Figure~\ref{fig:view} compares local anomaly and section errors with visual-condition annotations, ground-truth anomaly intervals, and ground-truth anatomical sections. Because only three validation videos were available, this analysis is exploratory. The observations below should therefore not be interpreted as population-level effects.

Across the three videos, common visual artifacts did not invariably produce prediction errors. Several extended intervals containing bubbles or reduced view were associated with low error. Conversely, most prominent error regions coincided with some degree of visibility degradation. For anomaly classification, errors were concentrated around specific ground-truth abnormal intervals rather than distributed across all artifact-containing regions. Video 13 provides a representative example. Anomaly error remained close to zero throughout most of the recording and increased mainly within the red ground-truth anomaly intervals. Section classification showed two recurring patterns. Brief error peaks frequently occurred near anatomical transitions, whereas sustained errors within otherwise stable sections were more often accompanied by no-view intervals. This pattern is particularly visible near the end of video 22. The visual-condition annotations also overlapped substantially. Bubbles, reduced view, and no view often occurred together, which prevents attribution of an error to a single artifact type. Such co-occurring and temporally clustered visibility loss is itself a characteristic challenge in capsule endoscopy. We therefore regard quality-aware reliability modeling, including visual-condition estimation, uncertainty prediction, and adaptive use of temporal context, as an important direction for future investigation.

\end{document}